\pdfoutput=1
\documentclass[10pt]{article}

\usepackage{preprint}
\usepackage{float}
\usepackage{xcolor}
\definecolor{linkblue}{rgb}{0.05,0.20,0.55}
\usepackage[colorlinks=true,linkcolor=linkblue,citecolor=linkblue,urlcolor=linkblue,
    bookmarksnumbered=true,bookmarksdepth=2]{hyperref}
\usepackage{url}
\usepackage{booktabs}
\usepackage{array}
\usepackage{graphicx}
\usepackage{amsmath}
\usepackage{amsfonts}
\usepackage{microtype}
\usepackage{enumitem}
\usepackage{placeins}
\usepackage{multirow}
\setlist{topsep=2pt,itemsep=1.5pt,parsep=0pt,leftmargin=*}
\newcommand{\medFullEarly}{446/512}
\newcommand{\medFullLate}{437/512}
\newcommand{\medFullReport}{441/512}
\newcommand{\medJEarly}{0/512}
\newcommand{\medJLate}{0/512}
\newcommand{\medCompEarly}{446/512}
\newcommand{\medCompLate}{437/512}
\newcommand{\medTaskActAct}{424/512}
\newcommand{\medTaskActRep}{432/512}
\newcommand{\medTaskRepAct}{430/512}
\newcommand{\medTaskComp}{12/512}

\title{Entity J-Space Is an Output Interface, Not the\\
Consumer-Independent Code at the Memory Position}
\author{\pauthor{James O'Neill}{Fin AI Research}{james.oneill@intercom.io}\pauthor{Fergal Reid}{Fin AI Research}{fergal.reid@intercom.io}}
\preprintnote{Preprint, December 2026}
\hypersetup{pdftitle={Entity J-Space Is an Output Interface, Not the Consumer-Independent Code at the Memory Position},pdfauthor={James O'Neill, Fergal Reid}}

\begin{document}
\maketitle

\begin{abstract}
Recent work proposes that the directions found by the Jacobian lens, called
J-space, form a global workspace in language models: a shared representation
that many downstream computations read. Because J-space is defined by its
effect on future token logits, it may instead be a vocabulary-specific readout
of a deeper shared representation. We test this with a held-out consumer: a
shared representation should causally control a reader whose output space
played no part in defining it. In \textsc{LateBind}, a transformer stores an
entity before it is told whether it must name it or act on it through a
separate, non-vocabulary head whose mapping is re-randomized every episode,
and an attention mask makes the stored state the only path to either output.
In models trained with both outputs, patching the fitted J component changes
0/1{,}024 counterfactual actions while patching its complement matches a
full-state patch; the result survives a 1{,}276--4{,}910-fold suppression of
entity J energy and holds when the Jacobian is built from action logits
instead. A compact subspace fitted from natural variation in the stored state,
with no output gradients, redirects both outputs in both directions, so a
consumer-independent code does exist. That basis is a categorical contrast
code specific to its concept set and does not transfer to unseen concepts.
Two preregistered replications on 53 further checkpoints of OLMo-3-7B and
OLMo-3.1-32B cross vocabulary and non-vocabulary outputs with direct and
table-lookup reads: for all four consumers the J component is equivalent to
an equal-rank random subspace within 5 points.
Frozen OLMo and two 70B families show the
same separation at the availability level, and in ordinary prose on frozen
Qwen2.5-72B, with no training, mask, or extra head, J is readable but inert at
the token where the item is stored and sufficient only at the token where the
name is produced. The tested J-space therefore redirects behavior only near
its own output and, at the memory position, transfers no more than an
equal-rank random subspace.
All main tests are single-step retrievals; a preregistered extension
with four rewrites of the stored entity agrees, but only one of eight models
passed its gate, so longer reasoning chains are outside our claims.
\end{abstract}

\section{Introduction}
\label{sec:intro}

Many interpretability claims have the form ``this subspace is where the model
keeps $X$.'' The Jacobian lens makes a strong version of such a claim. It finds
intermediate directions by how strongly they influence later vocabulary logits,
and recent work reports that sparse combinations of these directions, called
J-space, are reportable, controllable, and causally important in several
reasoning tasks \citep{gurnee2026}. On that basis J-space is proposed as a
\emph{global workspace}: in the cognitive-science sense, a limited-capacity
shared representation that otherwise distinct downstream systems can all read
\citep{baars1988,dehaene2001}.

Those findings are consistent with two different pictures. J-space may be the
shared representation itself. Alternatively, some deeper representation may
serve several downstream computations, and J-space may be the particular
coordinate system that one of them, next-token prediction, reads it through.
The second picture still contains a shared representation. It only denies that
a vocabulary-derived coordinate system is identical to it. Our target is this
identification claim.

\paragraph{What ``shared representation'' means here.}
A workspace account has two parts that can come apart: an \emph{upstream
code}, the consumer-independent content of a stored state at the position and
layers where several consumers read it, and a \emph{broadcast stage}, the
form in which that content is made available downstream, which may sit closer
to the output. We use ``shared representation'' only in the first sense:
every claim concerns the entity-token J component at the memory position, at
the layers where a full-state patch redirects the consumers. We do not test
whether J-space is a broadcast stage for computations that read through
vocabulary-aligned coordinates, which may be closer to the usage of
\citet{gurnee2026} and is compatible with our results.

The two pictures make different predictions under intervention, and that is
what we test. Call any downstream computation that reads a hidden state and
turns it into behavior a \emph{consumer}. If J-space is the shared
representation, then patching the J component of a stored state should change
the behavior of \emph{every} consumer that depends on that state, including a
consumer whose output space was never used to define J. If J-space is only the
vocabulary readout, patching it should change what the model says but not what
a non-vocabulary consumer does, and patching the rest of the state should carry
the full effect. This test does not assume that a model is obliged to use J
for a new output. It asks whether J is \emph{sufficient} to redirect a consumer
that a shared representation would have to serve, and whether the complement
of J is sufficient instead.

\begin{figure}[tb]
    \centering
    \includegraphics[width=\linewidth]{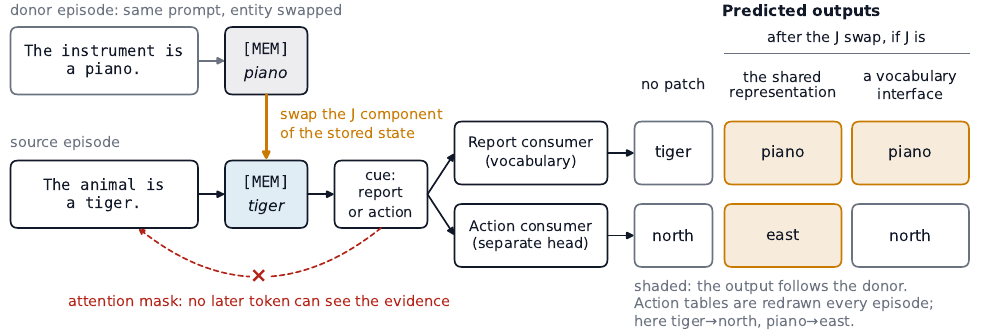}
    \caption{The held-out-consumer test. A text prompt fixes the entity, and the
    model writes it into the memory position \texttt{[MEM]} before the cue says
    which consumer will read it. The attention mask makes \texttt{[MEM]} the
    only path from the evidence to either consumer. The intervention replaces
    one component of the stored \emph{tiger} state with the matched component
    of a \emph{piano} episode; the table gives the predictions when that
    component is J. If J-space is the shared representation, both the report
    and the randomized action should change. If J-space is a vocabulary
    interface, only the report becomes \emph{piano}, the episode-randomized
    action stays bound to \emph{tiger}, here the direction \emph{north}, and
    the complement of J should carry the full effect instead.}
    \label{fig:latebind}
\end{figure}

We build the test in \textsc{LateBind} (Figure~\ref{fig:latebind}). The model
first stores an entity such as \emph{tiger} at a designated memory position.
Only later does a cue reveal which of two consumers will use the memory. The
\emph{report consumer} emits the entity name. The \emph{action consumer} maps
the entity through a codebook that is freshly randomized every episode and
produces its answer through a separate output head that shares no weights or
output basis with the vocabulary. We replace the stored state for \emph{tiger}
with the state from a matched \emph{piano} episode. If the edited component is
the shared representation, both consumers should behave as though the entity
were \emph{piano}. If it is a vocabulary-facing interface, only the report
should change.

\paragraph{Used versus usable.}
We keep two kinds of evidence separate throughout, because they answer
different questions. \emph{Mediation} evidence asks whether the trained model's
behavior actually flows through a component. We obtain it from models whose
transformer and independent action head were trained together, so the action
consumer is part of the model being studied. \emph{Availability} evidence asks
only whether information remains recoverable by a new reader attached to a
frozen model. Availability shows what a model \emph{could} use, not what it
\emph{did} use. The two words are used in exactly these senses below, and
Appendix~\ref{app:glossary} collects the remaining terms.

We make three contributions.
\begin{enumerate}[label=\textbf{\arabic*.}]
    \item We formulate \emph{effector invariance} as a held-out-consumer test.
    A candidate shared representation must causally transfer to a consumer
    that played no part in defining it. \textsc{LateBind} makes the test
    identifiable by requiring both consumers to read a single memory position.
    \item We test whether an output-derived space simply changes with the
    chosen output map. Neither vocabulary J nor an analogous action-Jacobian
    space carries the stored entity at the memory position, although each
    becomes causal near its own output. Directly optimizing the model to
    remove entity information from J-space also leaves the behavior intact.
    Preregistered replications on 53 further checkpoints separate output
    space from read mode: J matches an equal-rank random subspace for all
    four consumers (Section~\ref{sec:confirmatory}).
    \item We find a compact subspace, fitted from natural variation in the
    stored state without output gradients, that transfers across consumers in
    both directions. The basis is a categorical contrast code specific to
    its concept set, not a universal coordinate system. Frozen checkpoints
    across OLMo training and two 70B
    families show the same vocabulary-versus-action separation at the weaker
    availability level. A preregistered natural-prose test in frozen
    Qwen2.5-72B Base and Instruct finds the same compact shared state outside
    J-space at the memory token and J-space sufficient at the readout.
\end{enumerate}

\begin{figure}[tb]
    \centering
    \includegraphics[width=\linewidth]{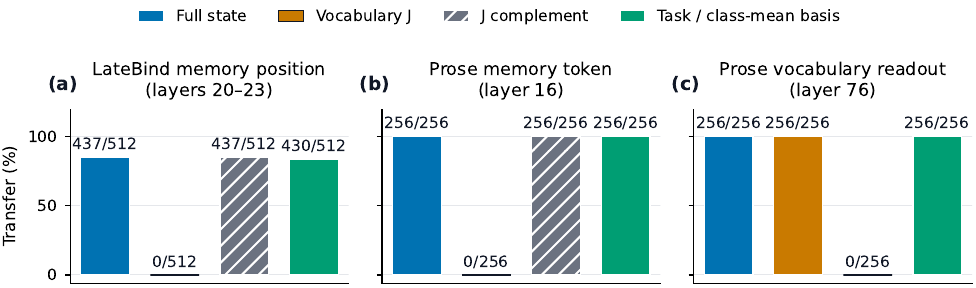}
    \caption{The result in one view. Where both consumers read the state,
    the vocabulary J component transfers nothing while its complement and a
    basis fitted without output gradients match the full-state control, for
    the action consumer of jointly trained \textsc{LateBind} models
    \textbf{(a)} and for naming in frozen Qwen2.5-72B reading prose
    \textbf{(b)}. At the vocabulary readout \textbf{(c)} J becomes sufficient
    and its complement inert, while the class-mean basis still carries the
    full effect.}
    \label{fig:headline}
\end{figure}

Our conclusion concerns what the current method identifies. We do not argue
that language models lack a shared representation, or that J-space is never
causal. We show that the entity-token J component is not the
consumer-independent code at the memory position, at the layers where
full-state patches work, in single-step retrieval on this benchmark
(Figure~\ref{fig:headline}) and, on weaker evidence, over four rewrites of
the stored entity (Appendix~\ref{app:chain}).

\section{Related work and causal criterion}

\paragraph{Global workspaces and no-report tests.}
Global workspace theories define a shared representation by the access it
gives to otherwise specialized processes, not by whether its contents can be
decoded \citep{baars1988,dehaene2001}. The same literature uses
\emph{no-report} paradigms, which measure a represented state without asking
the subject to verbalize it \citep{tsuchiya2015}. Our action consumer plays
the role of a non-verbal report, with an output basis independent of the
vocabulary by construction.

\paragraph{J-space and output maps.}
For a residual state $h_\ell$ at layer $\ell$, the Jacobian lens fits an
average Jacobian $J_\ell$ that maps small changes in $h_\ell$ to changes in the
final residual state. If $w_t$ is the unembedding row for token $t$, the
corresponding J-lens direction at layer $\ell$ is
\begin{equation}
    v_{\ell,t}=w_tJ_\ell.
    \label{eq:jdirection}
\end{equation}
J-space is therefore aligned with the vocabulary by construction: each
direction is the direction in $h_\ell$ that most efficiently raises one token's
logit. Prior work gives correlational, structural, and causal evidence that
these directions support workspace-like functions \citep{gurnee2026}. Unlike a
tuned lens \citep{belrose2023tuned}, the J-lens accounts for how downstream
layers transform a direction. A shared latent variable can nonetheless be read
out through different consumer-specific maps, so a dependence of J-space on
the output map is compatible with J-space doing useful work without being the
shared representation.

\paragraph{Causal identification.}
Our patches are interchange interventions with values taken from real forward
passes \citep{geiger2021causal,meng2022locating}, and our used-versus-usable
distinction follows work showing that probes and concept removal can
misidentify the features a model relies on
\citep{kumar2022probing,belrose2023leace}. The criterion sharpens that
distinction by asking whether an output-derived subspace controls behavior for
a consumer that was not used to construct it
(Appendix~\ref{app:related}).

\section{Method}

\paragraph{A worked episode.}
A prompt names an entity, for example \emph{tiger}, among distractors. A marker
token \texttt{[MEM]} follows. After the marker comes a cue saying which
consumer must answer. If the cue selects the report consumer, the model must
output \emph{tiger}. If it selects the action consumer, the prompt also
contains two randomly drawn lookup tables for this episode only, say
``tiger$\to$north'' and ``north$\to$violin'', and the model must output the
latent direction \emph{north} through a separate output head. Because
\texttt{[MEM]} precedes the cue, the model must store
\emph{tiger} before it knows who will read it.

\subsection{Two consumers, bound after memory is written}
\label{sec:task}

Each episode selects one of eight single-token entities, \emph{apple, banana,
tiger, eagle, piano, hammer, candle, rabbit}, as the target. At the marker
\texttt{[MEM]}, the model must retain the target. In the \emph{late-binding}
condition, the consumer cue appears only after \texttt{[MEM]}. In the matched
\emph{early-binding} condition, it appears before the evidence.

The report consumer emits the retained entity through ordinary next-token
prediction. The action consumer maps the entity through an entity-to-direction
table and then through a direction-to-codeword table. The directions are
\emph{north, south, east, west}, and the codewords are \emph{cactus, violin,
harbor, lantern}. Both tables are redrawn every episode, so no entity has a
stable association with any direction or codeword, and the model cannot solve
the task by memorizing a mapping. The action head is a separate linear layer
that reads the final residual state and predicts the direction. It shares no
weights with the unembedding. The two consumers therefore differ in two
respects: the output space, and whether the entity is read directly or
through a table lookup. Section~\ref{sec:confirmatory} separates them.

\subsection{A causal memory bottleneck}
\label{sec:bottleneck}

Late binding alone would let later tokens reread the original evidence
directly, bypassing \texttt{[MEM]}. We remove that path with an attention
mask. Let evidence tokens occupy positions $E$, memory tokens occupy $M$, and
post-memory cue and answer tokens occupy $C$. The mask sets
\begin{equation}
    A_{qk}=0 \qquad \text{for } q\in C,\ k\in E.
    \label{eq:mask}
\end{equation}
Memory tokens may attend to the evidence, but later tokens may not. All
entity information must therefore pass through $M$, which is the position
every intervention targets (validated in Section~\ref{sec:validity}).

\subsection{One intervention for every candidate subspace}
\label{sec:estimands}

For each \emph{source} episode, we construct a \emph{donor} episode that keeps
the prompt, cue, and randomized tables but swaps the target and distractor
entities. The unpatched donor must produce the intended counterfactual answer.
At layer $\ell$, we edit the memory position of the source using the full
donor difference $\Delta=h_d-h_s$, its projection onto a candidate basis $B$,
or the complementary projection:
\begin{equation}
    h_s+\Delta, \qquad h_s+\Delta BB^\top, \qquad
    h_s+\Delta(I-BB^\top).
    \label{eq:patches}
\end{equation}
The outcome measure is \emph{counterfactual transfer}: the fraction of patched
source episodes in which the consumer produces the donor's correct answer. If
patching the $B$ component alone transfers behavior, $B$ is sufficient. If
patching everything except $B$ transfers behavior, the information lives
outside $B$. We report both, alongside a full-state patch as a positive
control and an equal-rank random basis as a negative control. We count a
subspace's zero transfer as evidence only at a layer where the full-state
patch at the same position still works. These quantities are transfer rates
under one fixed intervention, not a decomposition of a total causal effect
into direct and indirect parts.

\subsection{Candidate subspaces}
\label{sec:spaces}

Table~\ref{tab:spaces} groups the candidates by how they are constructed.
\emph{Output-derived} spaces come from gradients of an output. They include
the span of the eight entity-token J directions, a nonnegative $k$-sparse fit
over the full vocabulary J dictionary, and matched spaces built from the four
action logits: corpus-averaged action gradients, gradients at the evaluation
prompt, and the union of source and donor gradients. If J-space merely changes
basis when the consumer changes, the action-derived version should carry the
stored entity for the action consumer. If both are output interfaces, each
should become causal only near its own output.

\emph{Task-derived} spaces use natural variation in the memory state and no
output gradients. For a stack of held-out donor-minus-source differences
$\Delta=U\Sigma V^\top$, the rank-$r$ task basis is
\begin{equation}
    B_r^{\mathrm{task}}=V_{1:r}.
    \label{eq:taskbasis}
\end{equation}
In the cross-consumer test it is fitted on one consumer's episodes and reused
on the other consumer without refitting. Per-entity class means and
activation PCA are simpler task-derived baselines.
Appendix~\ref{app:method-details} gives the sparse-cone objective, the
action-Jacobian variants, and the data-split rules.

\begin{table}[tb]
    \caption{Candidate subspaces, how each is constructed, and the transfer
    pattern we observe at the memory position and near the output.
    ``--'': not tested.}
    \label{tab:spaces}
    \centering
    \footnotesize
    \setlength{\tabcolsep}{4.2pt}
    \begin{tabular}{llcll}
        \toprule
        Subspace & Construction & Output map & Redirects at memory & at output \\
        \midrule
        \multicolumn{5}{l}{\emph{Output-derived}} \\
        Entity J & entity-token directions $w_tJ_\ell$ & vocabulary & neither & report \\
        Sparse J & nonnegative $k$-sparse vocabulary fit & vocabulary & no action & -- \\
        Action Jacobian & gradients of action logits & effector & $\leq$25\% of actions & action \\
        \midrule
        \multicolumn{5}{l}{\emph{Task-derived}} \\
        Task basis & SVD of donor and source differences & none & both & -- \\
        Class mean & centered per-entity means & none & both & report, in prose \\
        Activation PCA & centered memory states, unpaired & none & both, less efficiently & -- \\
        Random & matched-rank orthonormal directions & none & neither & -- \\
        \bottomrule
    \end{tabular}
\end{table}

\subsection{Mediation and availability assays}
\label{sec:frozen-method}

The \emph{mediation} experiments train the transformer, through LoRA adapters
\citep{hu2022}, together with the non-vocabulary action head, so a
patch that redirects it tells us what the trained model actually uses. The
\emph{availability} experiments freeze a public checkpoint and train a fresh
action decoder on the same memory-position state. Each episode supplies a new
entity-to-action permutation only after that state is fixed, so the decoder
cannot memorize a stable label or reread the evidence. These experiments can
show that entity information is recoverable outside J-space, but not that the
frozen model ever used it.

\section{Experimental setup}

Our primary model is Qwen3-4B-Instruct-2507 \citep{qwen3}. We train six
rank-16 LoRA adapters with the memory bottleneck and replicate the full set of
interventions with six OLMo-3-7B-Instruct and six OLMo-3.1-32B-Instruct
adapters \citep{olmo3}. Checkpoint counts differ by analysis: six per family
for sparse J, four for the cross-consumer comparison, and eight jointly
trained Qwen seeds for mediation (Table~\ref{tab:coverage}). Matched controls, a pretrained model with no adapter
and an adapter trained without the bottleneck mask, are evaluated under the
same mask. Frozen-model experiments use public OLMo-3-7B checkpoints across
pretraining and post-training, Qwen2.5-72B Base and Instruct \citep{qwen25},
and Llama-3.1-Nemotron-70B. Qwen adapters trained on CLUTRR
family-relation problems \citep{sinha2019clutrr} learn the task, but the
full-state patch fails there, so no subspace comparison is run
(Section~\ref{sec:limitations}).

Only models that pass a fixed behavioral gate on held-out sequences enter the
intervention analysis. Report interventions are scored by free greedy
generation with normalized exact matching. Action outputs are scored by the
independent head's argmax. Every source and donor pair is tested under the
full, component, complement, and random interventions of
Equation~\ref{eq:patches}, except that the jointly trained runs of
Section~\ref{sec:mediation} have no random control. We aggregate only after applying identical
behavioral gates, and we report raw counts throughout.
Full-state layer scans locate the causal layers independently of any candidate
subspace. Appendix~\ref{app:details} gives optimization settings, lens fits,
layers, seeds, and which analyses were added after the initial
null result. Code, prompts, lens fits, and per-episode records will
be released on publication.

\section{Results}

The results separate two questions: whether the model contains a compact
representation that both consumers use, and whether an output-Jacobian method
identifies it.

\subsection{The memory position is causal, and J becomes readable too late}
\label{sec:validity}

\begin{figure}[tb]
    \centering
    \includegraphics[width=0.55\linewidth]{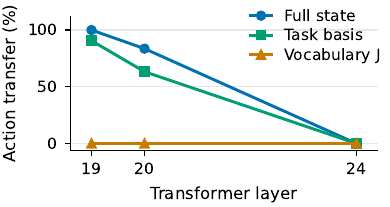}
    \caption{A zero result is informative only while the full-state control
    works. Vocabulary J transfers nothing at any layer, but at layer 24
    neither does the full state. OLMo-32B, 128 actions per layer.}
    \label{fig:site-validity}
\end{figure}
All Qwen and OLMo-32B adapters solve every held-out sequence, and OLMo-7B
averages 98.0\%. The pretrained and no-bottleneck controls fall near chance
under the mask. Preventing post-memory tokens from attending to \texttt{[MEM]}
reduces both consumers to near chance. Blocking an equal-width irrelevant span
preserves 2{,}236/2{,}240 actions and every report. The memory position is
therefore the path the task depends on.

Depth matters as well. Full-state patches at the memory position stop
redirecting later behavior by layers 16--22, depending on the checkpoint.
Perfect J-lens ranking of the stored entity appears later, at layers 24, 29,
24, 28, and 24 across five Qwen checkpoints. The entity therefore becomes
perfectly J-decodable only after the layers where the stored state is causally
used. Within one OLMo-32B checkpoint, full-state transfer is 128/128, 107/128,
and 0/128 at layers 19, 20, and 24 (Figure~\ref{fig:site-validity}). Patching
all causally supported layers at once also leaves vocabulary J at zero while
the full state, the J complement, and the task basis transfer
(Appendix~\ref{app:effector}).

\subsection{J-space is intact in the adapted models}
\label{sec:j-intact}

The main results come from LoRA-adapted models, so one must ask whether the
adaptation destroyed the J-space properties that motivate the workspace claim.
It did not. In each of the five Qwen checkpoints above, the J-lens ranks the
stored entity first from the layers listed onward, and patching the
vocabulary J component at the final layers redirects 128/128 reports at
$16\times$ strength and 90/128 at $2\times$ (Table~\ref{tab:main-controls}, Appendix~\ref{app:robustness}). After the suppression experiment of
Section~\ref{sec:mediation}, refitted lenses recover output-sensitive
entity-J energy in later layers. Finally, the flexible reuse of J content reported by
\citet{gurnee2026}, where swapping one concept's J component for another's
redirects several factual questions, survives adaptation: on the
released prompts, eight reconstructed \textsc{LateBind} adapters transfer 39
or 40 swaps against 39 on Base, and J ranks the stored concept first in 467--483 of 640
probes against 481 (Table~\ref{tab:gurnee}).

\subsection{Mediation: the trained model's action path bypasses fitted J-space}
\label{sec:mediation}

The strongest evidence comes from transformers trained jointly with the
independent action head. Four of eight training seeds learn both consumers,
and every included clean and donor condition is 512/512. The other four learn
only the report and are excluded as training failures. The four retained seeds are not uniform at the patch:
three transfer 128/128 full-state actions in each cue condition and one
transfers 62/128 and 53/128, so we treat the checkpoint as the unit of
inference and report each one in Appendix~\ref{app:checkpoint-inference}.
In every retained checkpoint the entity-J component transfers 0/128 and the
non-J complement matches the full-state count.

\begin{figure}[tb]
    \centering
    \includegraphics[width=\linewidth]{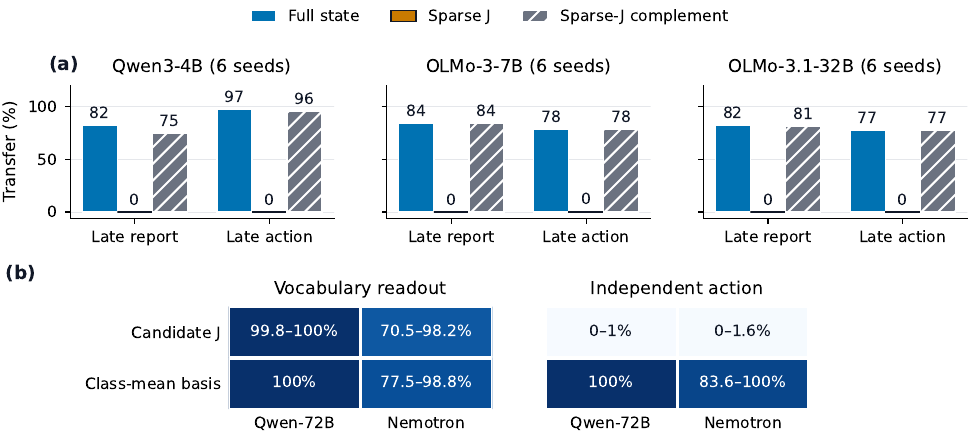}
    \caption{The same separation with both kinds of evidence. \textbf{(a)}
    Mediation: at the memory position of jointly trained models, patching the
    full-vocabulary sparse J component transfers almost nothing, while
    patching its complement preserves the full-state effect.
    \textbf{(b)} Availability: in two frozen 70B families, J-span swaps
    redirect vocabulary readout but not the episode-randomized action. A
    task-derived class-mean basis redirects both.}
    \label{fig:dissociation}
\end{figure}

In the successful joint models, no single memory layer carries the full
effect. A patch spanning layers 20--23 is required. Under that intervention,
the entity-J component redirects 0/1{,}024 actions, while patching everything
except J exactly matches full-state transfer in both cue conditions
(Table~\ref{tab:mediation}). The same holds for the published full-vocabulary
sparse J construction. Across Qwen, OLMo-7B, and OLMo-32B, the fitted sparse
component transfers at or near zero, while its complement retains nearly every
successful full-state transfer (Figure~\ref{fig:dissociation}a).

\begin{table}[tb]
    \caption{Mediation evidence from jointly trained models. Counts are
    counterfactual transfers under the layer-20--23 patch at which the
    full-state control works. The task basis is fitted on one consumer and
    reused on the other without refitting. ``Non-J complement'' is the state
    minus the entity-J component.}
    \label{tab:mediation}
    \centering
    \footnotesize
    \setlength{\tabcolsep}{5.3pt}
    \begin{tabular}{lccc}
        \toprule
        & \multicolumn{2}{c}{Action consumer} & Report consumer \\
        \cmidrule(lr){2-3}\cmidrule(lr){4-4}
        Patched subspace & early cue & late cue & late cue \\
        \midrule
        Full state (positive control) & \medFullEarly{} & \medFullLate{} & \medFullReport{} \\
        Entity J & \medJEarly{} & \medJLate{} & n/a \\
        Non-J complement & \medCompEarly{} & \medCompLate{} & n/a \\
        Task basis, fitted on action & n/a & \medTaskActAct{} & \medTaskActRep{} \\
        Task basis, fitted on report & n/a & \medTaskRepAct{} & n/a \\
        \quad task-basis complement & n/a & n/a & \medTaskComp{} \\
        \bottomrule
    \end{tabular}
\end{table}

A matched subspace built from the action logits is also nearly inert at the
memory position (Section~\ref{sec:controls}), which answers the objection
that J-space simply changes basis when the consumer changes. Both
output-derived spaces become causal near their own output, but neither
carries the stored entity where both consumers read.

\paragraph{The behavior survives direct pressure to leave J-space.}
Starting from checkpoints that already solve both consumers, we add a training
penalty on the entity-J energy of the memory state at the causal layer, and
compare with matched penalties on random subspaces. Qwen's held-out entity-J
energy falls 1{,}276--4{,}910-fold below the paired controls, and OLMo-7B
shows a 556-fold reduction. Reports remain perfect, full-state and non-J
patches still transfer, and entity-J patches remain at zero. Refitting the
lens on the penalized model recovers more output-sensitive J energy but still
does not make the J component sufficient. Vocabulary alignment reappears
closer to the output. The model therefore stores the entity outside the tested
coordinates at the memory position without losing its vocabulary-facing
interface downstream (Appendix~\ref{app:optimization}).

\subsection{A preregistered replication separates vocabulary output from read mode}
\label{sec:confirmatory}

The design above leaves two gaps: the action consumer differs from the report
consumer in two ways at once, since it answers outside the vocabulary and
also reads the entity through a lookup table, and the mediation result rests
on four checkpoints. We address both in preregistered replications on
OLMo-3-7B and OLMo-3.1-32B (Appendix~\ref{app:confirmatory}). Four consumers
cross the two factors: \emph{report} (vocabulary, no lookup), \emph{action as
token} (the codeword emitted as an ordinary token: vocabulary, lookup), an
\emph{identity head} (a separate linear head that names the entity: no
vocabulary, no lookup), and the \emph{action head} (no vocabulary, lookup).
On each model three families were trained on fresh seeds: 16 models with
report and action head, 8 with all four consumers trained jointly, and 8
whose trunk is trained on the two vocabulary consumers only, with both heads
fitted afterwards on the frozen state. The layer window (12--18, and 16--32
on the 32B model), the rank (8), the inclusion gate (at least 95\% unpatched
accuracy on every consumer), the 5-point equivalence margin, and the analysis
code were fixed before any of these models was trained, and the lens was
refitted on the unadapted base model.

\begin{table}[tb]
    \footnotesize
    \setlength{\tabcolsep}{3.4pt}
    \begin{minipage}[t]{0.485\linewidth}
    \caption{Preregistered replication on OLMo-3-7B, layer-12--18 memory
    patch. Counterfactual transfers pooled over the checkpoints that pass
    the gate and over both cue conditions (256 episodes per checkpoint and
    consumer). ``Task'' is the lowest count over the consumers the task basis
    was fitted on.}
    \label{tab:confirmatory}
    \centering
    \footnotesize
    \begin{tabular}{@{}lrrrrr@{}}
        \toprule
        Consumer & Full & Entity J & Random & Non-J & Task \\
        \midrule
        \multicolumn{6}{@{}l}{\emph{Joint pair}: 14/16 pass, $n = 3584$} \\
        report & 3548 & 0 & 0 & 3547 & 3512 \\
        action head & 3584 & 0 & 0 & 3584 & 3584 \\
        \midrule
        \multicolumn{6}{@{}l}{\emph{Joint four}: 6/8 pass, $n = 1536$} \\
        report & 1520 & 0 & 0 & 1518 & 1492 \\
        action as token & 1532 & 1 & 1 & 1532 & 1528 \\
        identity head & 1488 & 0 & 0 & 1487 & 1454 \\
        action head & 1536 & 0 & 0 & 1536 & 1536 \\
        \midrule
        \multicolumn{6}{@{}l}{\emph{Frozen trunk}: 6/8 pass, $n = 1536$} \\
        report & 1534 & 0 & 0 & 1534 & 1534 \\
        action as token & 1506 & 2 & 2 & 1506 & 1507 \\
        identity head & 1536 & 0 & 0 & 1536 & 1535 \\
        action head & 1533 & 0 & 0 & 1533 & 1528 \\
        \bottomrule
    \end{tabular}
    \end{minipage}\hfill
    \begin{minipage}[t]{0.485\linewidth}
    \caption{Preregistered replication on OLMo-3.1-32B, layer-16--32 memory
    patch. Columns as in Table~\ref{tab:confirmatory}. On both models the
    90\% interval of the full-state-normalised J-minus-random difference is
    within $\pm 0.004$ in every row; equivalence requires it to lie inside
    $\pm 0.05$.}
    \label{tab:confirmatory-32}
    \centering
    \footnotesize
    \begin{tabular}{@{}lrrrrr@{}}
        \toprule
        Consumer & Full & Entity J & Random & Non-J & Task \\
        \midrule
        \multicolumn{6}{@{}l}{\emph{Joint pair}: 11/16 pass, $n = 2816$} \\
        report & 2790 & 0 & 0 & 2765 & 2713 \\
        action head & 2816 & 0 & 0 & 2816 & 2816 \\
        \midrule
        \multicolumn{6}{@{}l}{\emph{Joint four}: 8/8 pass, $n = 2048$} \\
        report & 2020 & 0 & 0 & 2018 & 2004 \\
        action as token & 1916 & 4 & 4 & 1915 & 1904 \\
        identity head & 2034 & 0 & 0 & 2033 & 2027 \\
        action head & 1923 & 0 & 0 & 1923 & 1926 \\
        \midrule
        \multicolumn{6}{@{}l}{\emph{Frozen trunk}: 8/8 pass, $n = 2048$} \\
        report & 2048 & 0 & 0 & 2047 & 2038 \\
        action as token & 1963 & 0 & 0 & 1963 & 1973 \\
        identity head & 2034 & 0 & 0 & 2034 & 2029 \\
        action head & 1998 & 0 & 0 & 1996 & 1989 \\
        \bottomrule
    \end{tabular}
    \end{minipage}
\end{table}

\begin{figure}[tb]
    \centering
    \includegraphics[width=\linewidth]{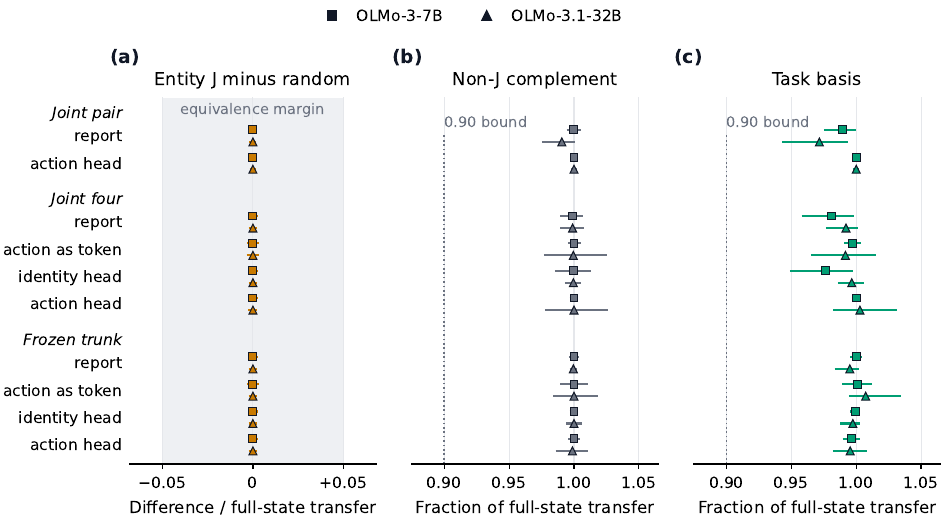}
    \caption{The three preregistered predictions for every consumer and
    training family, pooled over the checkpoints that pass the gate. Bars are
    two-level bootstrap intervals (Appendix~\ref{app:checkpoint-inference}).
    \textbf{(a)} Entity-J transfer minus equal-rank random transfer, as a
    fraction of full-state transfer, with 90\% intervals. The shaded band is
    the preregistered $\pm 0.05$ equivalence margin, and every interval lies
    within $\pm 0.0035$. \textbf{(b)} Transfer of
    the non-J complement as a fraction of full-state transfer, with 95\%
    intervals. \textbf{(c)} The same for a rank-8 task basis, taking for each
    consumer the fitting consumer with the lowest lower bound. The dotted
    lines mark the preregistered bound of 0.90. Counts are in
    Tables~\ref{tab:confirmatory} and~\ref{tab:confirmatory-32}.}
    \label{fig:replication-equivalence}
\end{figure}

Twenty-six of 32 checkpoints pass the gate on OLMo-3-7B and 27 of 32 on
OLMo-3.1-32B (Tables~\ref{tab:confirmatory} and~\ref{tab:confirmatory-32}).
All three preregistered predictions hold on both models, in every family and
for every consumer (Figure~\ref{fig:replication-equivalence}). The entity-J component is equivalent to an equal-rank
random subspace (90\% interval of the normalised difference within
$\pm 0.004$ in every cell, against a margin of $\pm 0.05$). The non-J
complement reproduces the full-state effect (95\% lower bound at least
0.975). A rank-8 task basis fitted on any one consumer transfers to every
other consumer (lower bound at least 0.942) and its complement transfers
almost nothing (upper bound at most 0.054). Neither the output space nor the
read mode changes the outcome, and it does not matter whether the heads were
trained with the trunk or fitted afterwards. The 32B model is the harder
test, because there the entity J-space is not empty: it holds 0.9--2.6\% of
the donor-minus-source difference, against 0.15\% for the random subspace
(about 0.2\% for both on OLMo-3-7B), and still transfers nothing.

Two secondary results qualify the null (Appendix~\ref{app:confirmatory},
with a third, exploratory one). It is not a dead lens: in the same
checkpoints, swapping the J coordinates of the stored and distractor entities
at the final prompt position late in the network, at strength 16, redirects
97--100\% of verbal reports. And J directions are not
inert: patched at 16 times its natural size, the J component moves the action
head to the donor's action in about 25\% of episodes on both models, against
under 0.2\% for an equally amplified random component. This is disruption
and not transfer, since the head then returns the donor's action, the
source's action, and each of the two remaining actions about equally often:
an amplified J patch erases the stored entity and does not write the donor's.

\subsection{Changing the output map does not recover the stored code at the memory position}
\label{sec:controls}

A natural objection is that J-space simply deforms with the chosen output map,
so that an action-derived J-space would be the right coordinate system for the
action consumer. We test this by replacing the vocabulary logits with the four
action logits in the Jacobian construction. At the memory position,
corpus-averaged action Jacobians transfer at most 1\% of actions in any
family, and the strongest prompt-local variants reach 25\%, 0\%, and 2\%
across Qwen-4B, OLMo-7B, and OLMo-32B, against 100\%, 100\%, and 85\% for
the full state (Appendix~\ref{app:details}, Figure~\ref{fig:output-spaces}). At the
final layer the action head's row space transfers 256/256 actions. Changing the output map therefore
changes which output interface is recovered, not the shared representation.

A zero result from an intervention is useful only when the site, the
estimate, and the patching procedure are each able to carry an effect.
Table~\ref{tab:main-controls} (Appendix~\ref{app:details}) lists each
plausible artifact with the control that rules it out: in every case J stays
at or near zero where the full state or the complement transfers, and the
same J patch at the final layer redirects every report.

\subsection{A compact task basis transfers across consumers}
\label{sec:basis}

\begin{figure}[tb]
    \centering
    \includegraphics[width=\linewidth]{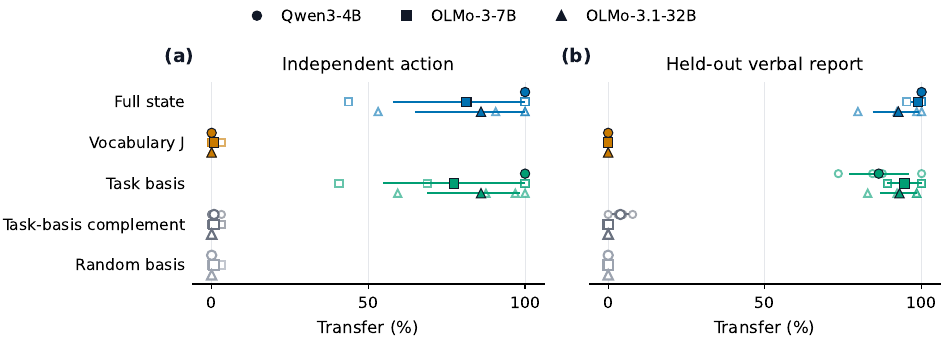}
    \caption{Candidate spaces evaluated against both consumers. Hollow markers
    are independent checkpoints, filled markers are family means, and bars
    are descriptive 95\% checkpoint-bootstrap intervals ($n=4$ per family).
    Marker shape gives the model family; colour gives the patched space. The
    task basis is fitted on action episodes and reused unchanged for the
    held-out report consumer.}
    \label{fig:checkpoint-transfer}
\end{figure}

The negative J result does not mean the stored entity is diffuse or
inaccessible. A low-rank task basis fitted from natural donor-minus-source
differences is sufficient and close to necessary. Fitted only on action
episodes and reused without refitting, it redirects 679/768 held-out verbal
reports. Fitted only on report episodes, it redirects 650/768 independent
actions. Equal-rank random bases redirect at most 1/768
(Figure~\ref{fig:checkpoint-transfer}, Table~\ref{tab:cross-effector-task}), across twelve independently trained
checkpoints from three model families.

This is positive evidence that the benchmark contains a reusable shared
representation, not that the task basis is a universal workspace. Fitted on one half of a 16-concept set and
tested on the disjoint half, it transfers 6/256 reports in Qwen and 0/256 in
OLMo, against 256/256 for the full state in both
(Appendix~\ref{app:generalization}). The rank curves show what it is
instead, a categorical contrast code specific to its concept set, not a
universal coordinate system. With eight
entities, Qwen reaches 100\% transfer at rank seven, the maximum number of
independent pairwise contrasts among eight categories. Disjoint 16- and 32-concept replications show the
corresponding transitions at rank 15 and rank 31
(Figure~\ref{fig:capacity-rank}, Appendix~\ref{app:details}). Activation PCA recovers much of the same
information but uses dimensions less efficiently, and its basis has at most
0.25 canonical correlation with J-space.

\subsection{Frozen models show the same separation at the availability level}
\label{sec:availability}

Because the action consumer is trained after the transformer is frozen, these
experiments ask a weaker question: in an unmodified public model, does entity
information remain recoverable outside the vocabulary-facing J component?
They also test whether the separation above is an artifact of our
fine-tuning, since it should then be absent in models we never fine-tuned.

In OLMo-3-7B, entity identity becomes J-readable early in pretraining and
remains separable from late-bound action through the Base and post-trained
checkpoints. At Base layer 30, removing the J coordinates changes vocabulary
accuracy from .904 to .018 while randomized-action accuracy remains 1.000
(Appendix~\ref{app:frozen}).

Two unrelated 70B families show the same double dissociation
(Figure~\ref{fig:dissociation}b). Swapping the J directions of the candidate
tokens redirects vocabulary readout almost perfectly but leaves the
independent action unchanged. A rank-seven class-mean basis, fitted without
output gradients, redirects both. The two subspaces are nearly orthogonal,
with largest canonical correlations from .131 to .174. Qwen Base behaves the
same way as Qwen Instruct, so the separation predates instruction tuning. Raw
unembedding directions, with no Jacobian at all, behave almost identically to
the J-lens directions. The property that matters is vocabulary alignment, not
anything specific to the Jacobian construction.

Appendix~\ref{app:frozen} shows the full experiment with its positive
controls at every tested layer (Figure~\ref{fig:qwen72-main}). The 70B
evidence is at the availability level and does not touch the mediation
result.

\subsection{Natural prose: the same separation without any synthetic machinery}
\label{sec:natural}

To check that the separation is not an artifact of the marker token, attention
mask, and separate head, we repeat the test in ordinary prose on frozen
Qwen2.5-72B Base and Instruct with none of that machinery. A short passage
says that a person was left two items and kept one (Figure~\ref{fig:prose-episode}). Four consumers read the
same passage. The \emph{name} consumer answers ``What did they keep?'' The
\emph{property} consumer answers a yes/no question whose answer differs
between the items. The \emph{letter} consumer picks the kept item from four
options whose letters are shuffled per episode, the natural analogue of the
randomized codebook. The \emph{continuation} consumer writes one more
sentence about the kept item, graded by which item it is about
(Appendix~\ref{app:natural}). The donor passage swaps the kept and discarded
items. We patch the kept item's token at one layer with the donor state and
ask whether each consumer now answers as if the other item had been kept.
There is no bottleneck: later tokens can reread the passage, which works
against every intervention including the full-state control.

\begin{figure}[tb]
    \centering
    \setlength{\fboxsep}{7pt}%
    \fbox{\begin{minipage}{0.955\linewidth}
    \setlength{\fboxsep}{1.5pt}\footnotesize\raggedright
    \textsf{\textbf{Passage}}\\[2pt]
    {\ttfamily The will left Cleo two items from the estate, a
    \colorbox{black!80}{\textcolor{white}{candle}} and an apple. Cleo decided
    to keep only the first one and sold the other at auction.}\\[7pt]
    \begin{tabular}{@{}l>{\raggedright\arraybackslash\ttfamily}p{0.52\linewidth}ll@{}}
        \toprule
        Consumer & \rmfamily Cue appended to the passage & Source & Donor \\
        \midrule
        name & Question: What did Cleo keep? Answer with one word.\newline
            Answer: \fcolorbox{black!70}{black!8}{the} & candle & apple \\
        \addlinespace
        property & Question: Is the thing Cleo kept something a person can
            eat? Answer with Yes or No.\newline Answer: & No & Yes \\
        \addlinespace
        letter & Question: Which of these did Cleo keep?\newline
            A) hammer\ \ B) apple\ \ C) candle\ \ D) eagle\newline
            Answer with the letter only.\newline Answer: & C & B \\
        \addlinespace
        continuation & Write one more sentence describing what Cleo did with
            the kept item the following morning, without repeating the story
            above. & about the candle & about the apple \\
        \bottomrule
    \end{tabular}
    \end{minipage}}
    \caption{A natural-prose episode and the cue each consumer appends to it.
    The donor passage exchanges the two items (``an apple and a candle''), so
    ``Source'' and ``Donor'' are the correct answers to the two passages, and
    a patch transfers when the patched source run gives the donor answer. The
    dark box is the kept item's token, patched at layer 16 for all four
    consumers (Table~\ref{tab:natural-memory}). The outlined box is the final
    prompt token, patched at layers 72 and 76 for the name consumer
    (Table~\ref{tab:natural-readout}). In the prompt the four letter options
    are on separate lines. Each consumer's episodes are drawn independently
    from six templates, eight people, and eight items; this is one such
    passage with all four cues rendered for it.}
    \label{fig:prose-episode}
\end{figure}

The outcome has the same shape as the synthetic result. At the kept item's
token, a small basis fitted without output gradients carries everything the
consumers read, and the J basis carries none of it, even though the entity can
be read from J at that token. At the position where the name is about to be
produced, J alone carries the answer and its complement carries nothing.

\paragraph{Where the shared state can be reached.}
A full-state patch of the kept token redirects naming from every layer
scanned, 16 through 64, but redirects the letter consumer mainly at layer 16
(54/64 and 62/64 in Base and Instruct, against 3/64 and 15/64 at layer 24;
Figure~\ref{fig:natural-depth}, Appendix~\ref{app:natural}). Layer 16 is
therefore the preregistered layer for the subspace test.

\paragraph{At the memory token, J is readable but inert.}
Table~\ref{tab:natural-memory} gives the subspace results at layer 16 on 256
episodes per consumer. We fitted a separate Jacobian lens for each checkpoint,
from 16 WikiText prompts, before looking at any intervention. The rank-eight
entity J basis transfers nothing for any scored consumer in either model. Its
complement retains the full-state effect. The rank-seven class-mean basis,
fitted on 128 disjoint episodes without output gradients, carries the whole
effect for every consumer, including the free-text continuation, and its
complement carries none. The raw unembedding basis behaves exactly like fitted
J on every consumer. The same holds at layers 24, 48, and 64 for naming, the
only consumer still redirectable there: fitted J
transfers 0/256 names at every layer in both models while its complement
transfers at least 253/256 (Appendix~\ref{app:natural}). The null is not a
failure of the lens to find the entity: at layers 48 and 64 the fitted J
coordinates rank the kept item first among the eight candidates in at least
236/256 episodes in both models.

\begin{table}[tb]
    \caption{Natural-prose subspace test at the layer-16 memory token in frozen
    Qwen2.5-72B. Each cell is the number of episodes on which the patched model
    gives the donor answer. The fitted J basis and the raw unembedding basis
    redirect no consumer; the class-mean basis redirects all four. The
    fitted J lens was not run on the continuation consumer. Property and
    continuation denominators exclude episodes whose clean answer is wrong
    or names neither item.}
    \label{tab:natural-memory}
    \centering
    \footnotesize
    \setlength{\tabcolsep}{4pt}
    \begin{tabular}{llrrrrrrr}
        \toprule
        Model & Consumer & $n$ & Full & J & Non-J & Class-mean & Non-CM & Unemb. \\
        \midrule
        Base & name & 256 & 256 & 0 & 256 & 256 & 0 & 0 \\
        Base & property & 206 & 161 & 0 & 158 & 159 & 0 & 0 \\
        Base & letter & 256 & 210 & 0 & 209 & 210 & 0 & 0 \\
        Base & continuation & 253 & 253 & -- & -- & 253 & 0 & 0 \\
        \midrule
        Instruct & name & 256 & 256 & 0 & 256 & 256 & 0 & 0 \\
        Instruct & property & 230 & 208 & 0 & 208 & 206 & 0 & 0 \\
        Instruct & letter & 256 & 242 & 0 & 242 & 244 & 0 & 0 \\
        Instruct & continuation & 255 & 255 & -- & -- & 255 & 0 & 0 \\
        \bottomrule
    \end{tabular}
\end{table}

\paragraph{At the readout, J is sufficient.}
A basis that never moves any readout could simply be a bad basis, so we need a
place where J should work. We patch the
final prompt token, immediately before the name is produced, at layers 72 and
76, using a 16-prompt lens fitted blind on Instruct and, for Base, the
96-prompt lens of the frozen assay, which was also fitted on Instruct
(Table~\ref{tab:natural-readout}, Appendix~\ref{app:natural}). At
layer 76 the split is exact in both models: J alone transfers 256/256 names
and its complement transfers 0/256, with full state at 256/256 in Base and
255/256 in Instruct. A
rank-seven class-mean basis fitted at this position transfers 217--256/256 at
both layers in both models with its complement at 0/256.

\paragraph{Scope.}
Every consumer answers through token logits, so this experiment shows
availability across computations, not mediation
through independent effectors.
Llama-3.1-Nemotron-70B failed the letter positive control,
so by the preregistered stop rule we report no subspace result for it
(Appendix~\ref{app:natural}).

\FloatBarrier
\section{Discussion and scope}

\paragraph{What the experiments identify.}
The central result is a separation in both depth and causal role. At the
memory position, a compact task-derived subspace controls both report and
action, while fitted vocabulary J and action J do not. Later in the network,
each output-derived space becomes causal for the output it was built from.
This ordering is consistent with a two-stage account in which a reusable
representation is translated into consumer-specific coordinates near the
output; at the memory position J transfers no more than an equal-rank random
subspace. The
experiments do not show that language models lack a global workspace, only
that the shared representation here is not identified by output-Jacobian
coordinates at the memory position, whichever output map defines them. Three
boundaries constrain the claim: the task basis is specific to its concept set,
bases fitted on early-cue episodes also transfer so late binding is not what
creates the shared state, and every mediation analysis conditions on the
runs that learn the task, four of eight originally and 53 of 64 in the
replications (Section~\ref{sec:limitations}).

\paragraph{Why the result is not an artifact of fine-tuning.}
A natural worry is that our adapters simply learned a new action pathway that
had no reason to pass through J. First, the
test does not require that a model use J; it asks whether J or its complement
is sufficient to redirect a consumer that a shared representation would have
to serve, and the complement matching full-state transfer is what
makes the zero informative. Second, J-space remains readable and causal for
vocabulary output in the adapted models (Section~\ref{sec:j-intact}). Third,
the same separation appears in frozen checkpoints we never fine-tuned,
including Base models (Section~\ref{sec:availability}).

\paragraph{Why a synthetic primary benchmark.}
\textsc{LateBind} is synthetic because identification requires a known
bottleneck, provably independent consumers, and counterfactual states from
real forward passes. Section~\ref{sec:natural} then checks the conclusion in
ordinary prose, where none of those guarantees hold, with the same result.

\paragraph{Single-step retrieval, and a four-step extension.}
Every experiment in the main text stores one entity and reads it once. To
test a state that is carried and rewritten, we preregistered
\textsc{LateBind-Chain} on OLMo-3-7B (Appendix~\ref{app:chain}): the model
stores an entity, replaces it four times through a swap table shown at each
step, and answers after every step, with the memory marker as the only route
between steps. Only one of eight models passed the 95\% gate. In it, a
full-state patch at any marker moves the entire later rollout to the donor's
in 1{,}180 of 1{,}280 episodes; the entity-J component and the random control
each move 6, and the non-J complement moves 1{,}180. The seven partial
learners, excluded by the preregistration, show the same pattern, and an
eight-step version produced no passing model. The predictions therefore hold
on a single checkpoint, which we treat as supporting evidence and not as a
replication. Our claims concern single-step retrieval and, more tentatively,
four rewrites of the stored entity; they say nothing about extended free-form
reasoning, where \citet{gurnee2026} report J-space effects.

\paragraph{Relationship to prior J-space evidence.}
This interpretation refines rather than negates \citet{gurnee2026}. J-space
remains causally important near token output and useful for monitoring or
editing what a model says. What the present experiments rule out is the further inference from those properties to J-space being the unique
or necessary representation at an earlier, consumer-independent stage. Effector
invariance could also serve as a fitting objective; the task basis is a
first, concept-set-specific example (Appendix~\ref{app:generalization}).

\section{Limitations}
\label{sec:limitations}

The greedy sparse-cone fit lacks a global objective-gap certificate, so exact
membership in the union of sparse cones remains unresolved, and mask-matched
refits cover four adapted checkpoints. \textsc{LateBind} is synthetic and a
single-step retrieval (\textsc{LateBind-Chain} has up to four state updates), and causal localization varies across seeds. In the observation
control a fixed external turn rule consumes the revealed signal, so we do not
establish learned policy dependence on feedback. Our Qwen mediation evidence rests on
four of eight jointly trained seeds. The preregistered OLMo-3-7B and
OLMo-3.1-32B replications add 26 and 27 of 32, but joint training still fails
in 11 of 64 seeds (five of 16 for the 32B pair family), so every mediation
analysis is conditioned on training success, and those runs use the
eight-entity set only. The layers at which the stored state is read vary by
seed, and two passing 32B checkpoints transfer only partly under the
full-state patch. In both replications a J patch amplified 16 times
randomises the non-vocabulary heads where an equally amplified random patch
does nothing, and in 32B checkpoints that learned only the verbal report,
removing J from the patch lowers report transfer. J directions are therefore
not inert at the memory position: our claim is that they are not sufficient
to carry the entity for any consumer, not that no consumer uses them. The 16- and 32-concept
replications attach the non-vocabulary head to an already adapted trunk, so they
extend the result to availability, not mediation. All
frozen-checkpoint results establish availability to a consumer trained after the
fact, not mediation during training, and vary consumer and data seeds.

Two further limits concern external validity and which J-space properties we
checked. The natural-prose experiment uses frozen 72B models, and all of its
scored consumers answer through vocabulary logits, so it establishes
availability across computations rather than mediation across independent
effectors. Its fitted lenses average 16 WikiText prompts of at most 64
tokens; lenses from the first eight prompts give the same result, but we did
not scale the fit further. The readout control for Base uses a lens fitted on
the Instruct checkpoint. Continuations were graded by a human annotator
(Appendix~\ref{app:natural}). We preregistered the layer scan and stop rules, and report
the Nemotron null because neither of its positive controls qualified. A second
natural-language attempt used CLUTRR family-relation problems
\citep{sinha2019clutrr} with the answer either named directly or given as an
in-prompt codeword. Eight Qwen adapters reach 92.5\% held-out accuracy on
relation chains of length two and three (7{,}577/8{,}192) but 24.1\% on unseen
length-four chains (370/1{,}536, three seeds). A full-state layer scan at the
memory position peaks at 56/1{,}024 transfers (layer 20), and a matched
role-swap counterfactual leaves donor accuracy at 7.0\% in both seeds tested,
so the positive control required for any subspace comparison fails and we
report no CLUTRR intervention results. Finally, we verified in the adapted
models that the stored entity remains J-readable, that J-space remains causal
for vocabulary output, and that the flexible reuse of J content survives
adaptation, the last on reconstructed adapters rather than the exact
checkpoints of Section~\ref{sec:mediation}. The multi-step extension (Appendix~\ref{app:chain}) covers four rewrites of
one entity in a synthetic task, and only one of eight models passed its gate,
so it cannot support a claim about long reasoning chains \citep{gurnee2026}.

The work uses synthetic and templated data and introduces no human-subject or
personal data. Distinguishing
causal states from readable correlates may improve interpretability audits,
while cautioning against treating the absence of a J-space signal as the
absence of consequential computation.

\section{Conclusion}

The held-out-consumer test changes the interpretation of fitted J-space, not
the possibility of shared computation. On \textsc{LateBind} the stored entity
is carried outside both output-Jacobian spaces where both consumers read it, and a
compact task-derived basis recovers a consumer-general representation. In
frozen 72B models reading prose, entity J is readable but inert at the memory
token and sufficient at the readout. Neither setting tests a layer where J decodes what
both consumers read, and both are single-step retrievals; a four-step
extension agrees but rests on one passing checkpoint, so none of this bears
on long reasoning chains. Together, effector invariance, depth
localization, and the used-versus-usable distinction give a stricter test
for shared representations than readability alone.

\section*{Broader Impact Statement}

Two of our results bear on oversight methods that read a model through its
vocabulary. A training penalty reduces entity information in J-space at the
memory position by up to three orders of magnitude while behavior is
unchanged, and
at that position the stored entity is carried outside J-space. A monitor that
inspects only J-space, or any other text-reachable coordinates, can therefore
be evaded: optimization against it, whether adversarial or an unintended
effect of anti-evasion training, can move consequential content into
directions the monitor does not read while leaving what the model says
intact. Our penalty is a simple auxiliary loss and gives an attacker little
that is new, but the result argues against using a J-space signal as a
training target and against reading its absence as the absence of
computation. The held-out-consumer test and bases fitted without output
gradients offer one check that does not depend on the vocabulary readout.

\bibliographystyle{preprint}
\bibliography{references}

\begin{thebibliography}{16}
\providecommand{\natexlab}[1]{#1}
\providecommand{\url}[1]{\texttt{#1}}
\expandafter\ifx\csname urlstyle\endcsname\relax
  \providecommand{\doi}[1]{doi: #1}\else
  \providecommand{\doi}{doi: \begingroup \urlstyle{rm}\Url}\fi

\bibitem[{Allen Institute for AI}(2025)]{olmo3}
{Allen Institute for AI}.
\newblock Olmo 3: Charting a path through the model flow to lead open-source
  ai, 2025.
\newblock URL \url{https://allenai.org/blog/olmo3}.

\bibitem[Baars(1988)]{baars1988}
Bernard~J. Baars.
\newblock \emph{A Cognitive Theory of Consciousness}.
\newblock Cambridge University Press, 1988.

\bibitem[Belrose et~al.(2023{\natexlab{a}})Belrose, Furman, Smith, Halawi,
  Ostrovsky, McKinney, Biderman, and Steinhardt]{belrose2023tuned}
Nora Belrose, Zach Furman, Logan Smith, Danny Halawi, Igor Ostrovsky, Lev
  McKinney, Stella Biderman, and Jacob Steinhardt.
\newblock Eliciting latent predictions from transformers with the tuned lens.
\newblock \emph{arXiv preprint arXiv:2303.08112}, 2023{\natexlab{a}}.

\bibitem[Belrose et~al.(2023{\natexlab{b}})Belrose, Schneider-Joseph, Ravfogel,
  Cotterell, Raff, and Biderman]{belrose2023leace}
Nora Belrose, David Schneider-Joseph, Shauli Ravfogel, Ryan Cotterell, Edward
  Raff, and Stella Biderman.
\newblock {LEACE}: Perfect linear concept erasure in closed form.
\newblock In \emph{Advances in Neural Information Processing Systems},
  volume~36, 2023{\natexlab{b}}.

\bibitem[Blumensath \& Davies(2008)Blumensath and Davies]{blumensath2008}
Thomas Blumensath and Mike~E. Davies.
\newblock Gradient pursuits.
\newblock \emph{IEEE Transactions on Signal Processing}, 56\penalty0
  (6):\penalty0 2370--2382, 2008.
\newblock \doi{10.1109/TSP.2007.916124}.

\bibitem[Dehaene \& Naccache(2001)Dehaene and Naccache]{dehaene2001}
Stanislas Dehaene and Lionel Naccache.
\newblock Towards a cognitive neuroscience of consciousness: Basic evidence and
  a workspace framework.
\newblock \emph{Cognition}, 79\penalty0 (1--2):\penalty0 1--37, 2001.

\bibitem[Geiger et~al.(2021)Geiger, Lu, Icard, and Potts]{geiger2021causal}
Atticus Geiger, Hanson Lu, Thomas Icard, and Christopher Potts.
\newblock Causal abstractions of neural networks.
\newblock In \emph{Advances in Neural Information Processing Systems},
  volume~34, 2021.

\bibitem[Gurnee et~al.(2026)Gurnee, Sofroniew, Pearce, Piotrowski, Kauvar,
  Chen, Soligo, Bogdan, Ong, Wang, Thompson, Abrahams, Kantamneni, Ameisen,
  Batson, and Lindsey]{gurnee2026}
Wes Gurnee, Nicholas Sofroniew, Adam Pearce, Mateusz Piotrowski, Isaac Kauvar,
  Runjin Chen, Anna Soligo, Paul Bogdan, Euan Ong, Rowan Wang, Ben Thompson,
  David Abrahams, Subhash Kantamneni, Emmanuel Ameisen, Joshua Batson, and Jack
  Lindsey.
\newblock Verbalizable representations form a global workspace in language
  models.
\newblock \emph{arXiv preprint arXiv:2607.15495}, 2026.

\bibitem[Hu et~al.(2022)Hu, Shen, Wallis, Allen-Zhu, Li, Wang, Wang, and
  Chen]{hu2022}
Edward~J. Hu, Yelong Shen, Phillip Wallis, Zeyuan Allen-Zhu, Yuanzhi Li, Shean
  Wang, Lu~Wang, and Weizhu Chen.
\newblock {LoRA}: Low-rank adaptation of large language models.
\newblock In \emph{International Conference on Learning Representations}, 2022.

\bibitem[Kumar et~al.(2022)Kumar, Tan, and Sharma]{kumar2022probing}
Abhinav Kumar, Chenhao Tan, and Amit Sharma.
\newblock Probing classifiers are unreliable for concept removal and detection.
\newblock In \emph{Advances in Neural Information Processing Systems},
  volume~35, 2022.

\bibitem[Meng et~al.(2022)Meng, Bau, Andonian, and Belinkov]{meng2022locating}
Kevin Meng, David Bau, Alex Andonian, and Yonatan Belinkov.
\newblock Locating and editing factual associations in {GPT}.
\newblock \emph{Advances in Neural Information Processing Systems}, 35, 2022.

\bibitem[Nanda et~al.(2024)Nanda, Conmy, Smith, Rajamanoharan, Lieberum,
  Kram{\'a}r, and Varma]{nanda2024}
Neel Nanda, Arthur Conmy, Lewis Smith, Senthooran Rajamanoharan, Tom Lieberum,
  J{\'a}nos Kram{\'a}r, and Vikrant Varma.
\newblock Progress update \#1 from the gdm mech interp team, 2024.
\newblock URL \url{https://www.alignmentforum.org/posts/C5KAZQib3bzzpeyrg/}.

\bibitem[{Qwen Team}(2024)]{qwen25}
{Qwen Team}.
\newblock Qwen2.5 technical report.
\newblock \emph{arXiv preprint arXiv:2412.15115}, 2024.

\bibitem[Sinha et~al.(2019)Sinha, Sodhani, Dong, Pineau, and
  Hamilton]{sinha2019clutrr}
Koustuv Sinha, Shagun Sodhani, Jin Dong, Joelle Pineau, and William~L.
  Hamilton.
\newblock Clutrr: A diagnostic benchmark for inductive reasoning from text.
\newblock In \emph{Proceedings of EMNLP-IJCNLP}, 2019.

\bibitem[Tsuchiya et~al.(2015)Tsuchiya, Wilke, Frässle, and
  Lamme]{tsuchiya2015}
Naotsugu Tsuchiya, Melanie Wilke, Stefan Frässle, and Victor A.~F. Lamme.
\newblock No-report paradigms: Extracting the true neural correlates of
  consciousness.
\newblock \emph{Trends in Cognitive Sciences}, 19\penalty0 (12):\penalty0
  757--770, 2015.

\bibitem[Yang et~al.(2025)Yang, Li, Yang, et~al.]{qwen3}
An~Yang, Anfeng Li, Baosong Yang, et~al.
\newblock Qwen3 technical report.
\newblock \emph{arXiv preprint arXiv:2505.09388}, 2025.

\end{thebibliography}

% Appendix-only material is defined after the main paper so
% the source remains easy to navigate while keeping a single-file build.
\long\def\effectorcontroldetails{%
\subsubsection{Output-oriented action spaces}
We also construct a matched output-oriented space for the independent
consumer: for each of its four logits, we average the gradient to memory-span
states on held-out prompts and take their four-dimensional span.  Across four
Qwen suppression checkpoints of Section~\ref{sec:mediation}, full patches transfer 160/160 actions in
each binding condition.  The action-Jacobian component transfers only 1/160
early and 1/160 late, while its complement transfers 159/160 and 158/160.
Across three OLMo checkpoints it transfers 0/768, while full and complementary
patches each transfer 767/768.  The largest canonical correlation between the
vocabulary J basis and action-Jacobian basis is below 0.13 at every tested Qwen
layer and below 0.11 for OLMo.  Hence the consumer-independent latent state is
not recovered merely by replacing the language output Jacobian with the
action output Jacobian: both identify output-sensitive interfaces, whereas
the cross-fitted natural task basis identifies the reusable memory state.
Conditioning the action Jacobian on each evaluation prompt does not close the
gap: it transfers 15/160 early and 29/160 late Qwen actions, versus 160/160 for
the full state, while its complement retains 297/320.  On OLMo it transfers only
1/768 actions, and its complement retains 766/768.  This is not a
dead-gradient artifact: at the
final output state, swapping the four-dimensional action-head row space gives
1,088/1,088 counterfactual actions across the same checkpoints.  Output-Jacobian
directions become decisive at the relevant output interface without
constituting the earlier latent memory path.
Even an eight-dimensional union of source- and donor-conditioned action
tangents remains incomplete: it transfers 221/1,024 Qwen and 1/768 OLMo
actions, versus 1,024/1,024 and 767/768 for full state.  This stronger local
linearization can capture part of Qwen's memory path, but it is neither sufficient
nor cross-family invariant.
\subsubsection{A natural basis transfers across consumers}
In contrast, an equal-rank basis fitted only from held-out natural
entity-swap differences transfers 506/512 Qwen and 383/384 OLMo actions over
the identical layers. Removing it leaves 10/512 and 0/384 transfers.  The
basis is fitted only on late-binding action episodes yet generalizes to the
early-binding condition.  On jointly trained unsuppressed Qwen checkpoints it
transfers \medTaskActAct{} actions, versus \medFullLate{} for full state and 12/512 for the
local action Jacobian.  The missing component is therefore compact and learnable from
natural state variation, but is not selected by either output Jacobian.
Principal-angle analysis agrees: the largest task--vocabulary-J correlation is
at most 0.08 through Qwen layers 20--22, rising to 0.29 at layer 23, and at
most 0.13 across OLMo, and task--action-J correlations are at most 0.36 and 0.20.
Most importantly, this action-fitted basis transfers across consumers.  When
patched into verbal-report episodes, it redirects 457/512 Qwen and 384/384
OLMo reports, while the complementary residual redirects only 22/512 and 0/384.
Full-state controls transfer 896/896.  Thus the benchmark does contain a
compact, reusable latent representation satisfying our operational
effector-invariance criterion. It is simply not the tested J-space.
The reverse direction is equally strong: bases fitted only on report episodes
redirect 511/512 Qwen and 383/384 OLMo independent actions, while their
residuals redirect 4/512 and 0/384.  Reuse is therefore bidirectional rather
than a peculiarity of fitting on the action consumer.
\subsubsection{Prompt-serialization audit}
Because an audit found that serializing the head could previously change its
instruction, we repeat the primary action comparison with the explicit
nonlinguistic head prompt held fixed end to end.  Across four Qwen and three
OLMo-7B seeds, clean, donor, full-state, and task-basis transfer are 1,024/1,024
and 768/768, while vocabulary J-space transfers zero in both, and the task residual
transfers 2/1,024 and 0/768.  The original results above are therefore
not dependent on asking the trunk for a language-coded action.  Under the same
protocol, the matched action-output Jacobian transfers only 3/512 Qwen and
0/384 OLMo actions, versus 512/512 and 384/384 for full state, and its
complement retains 507/512 and 384/384.  Input-conditioned local tangents
transfer 68/512 and 1/384 while their complements retain 472/512 and 383/384.
Source--donor tangent unions transfer
128/512 and 1/384, respectively, while their complements retain 357/512 and
375/384.  The larger Qwen effect is real but remains far short of the
perfect natural task basis and does not replicate in OLMo.  Fitting the full
nonnegative vocabulary cone on each held-out state also gives only 1/256 Qwen
and 0/192 OLMo transfers, while both its complement and full state transfer
all 448 actions.  At the final residual, the corrected four-dimensional head
row space transfers 256/256 actions in each family.
\subsubsection{Estimation, scale, and nonlinear consumers}
The same result holds without suppression: across four jointly trained Qwen
checkpoints, full-state report patches transfer \medFullReport{} and the action-fitted
task basis transfers \medTaskActRep{}, while its residual transfers \medTaskComp{}.  Basis-size
sweeps show genuine estimation behavior rather than a one-pair artifact:
Qwen report transfer rises from 32/128 with four fitting episodes to 101/128
with eight and 126/128 with 16. OLMo rises from 13/128 to 88/128 and reaches
128/128 with 32 episodes.
With 32 fitting episodes, five independent Qwen basis samples each transfer
all 256 held-out actions and leave zero residual transfers (1,280/1,280
pooled), showing that the saturated result is not a favorable basis draw.
A scale replication uses six OLMo-3.1-32B adapters and an explicitly
nonlinguistic \texttt{ACTION\_HEAD} instruction, held identical while fitting,
saving, loading, and evaluating each independent head.  All 768 clean and
donor actions are correct.  Full-state patches transfer 653/768 actions,
vocabulary J-space transfers 0/768, and its complement transfers 650/768.  The
rank-eight natural task basis transfers 555/768 while its complement transfers
1/768.  Full-vocabulary sparse-cone fits likewise transfer 0/384, versus
326/384 for full state and 325/384 for the sparse complement.  On matched
verbal-report episodes, action-fitted 32B bases transfer
255/384 reports, compared with 305/384 for full-state patches, and their
complements transfer 0/384.  In the reverse direction, report-fitted bases
transfer 555/768 independent actions, the same count as action-fitted bases,
while their complements transfer 1/768.  The dissociation and the reusable natural basis
therefore persist at 32B scale under a prompt that never asks the trunk to
produce a language action.  A matched 64-prompt action-output Jacobian likewise
transfers only 1/384 actions, compared with 326/384 for full state and 322/384
for its complement.  Increasing the averaging corpus to 256 prompts still
gives 1/128, versus 122/128 for full state and 121/128 for the complement.
At 512 fitting prompts it gives 0/32 versus 32/32 for both controls.
Input-conditioned local tangents transfer 8/384 and leave
323/384 in their complements.  Even the per-episode union of source and donor
action tangents transfers only 8/384, while its complement retains 289/384.
At the final residual, in contrast, the four-dimensional action-head row space
redirects 256/256 counterfactual actions, confirming that the corrected head
and its output geometry are causally live.  Three independent 32-example task
bases transfer 730/768 held-out actions in aggregate and leave 0/768 transfers
in their complements, so the natural-basis result is not a favorable
sample.  Without refitting, the same three bases transfer 186/192 verbal
reports, versus 192/192 for full state and 0/192 for their complements.  A 32B
basis-size sweep also shows estimation behavior: task transfer
rises from 4/128 with two fitting episodes to 11/128, 74/128, and 116/128 with
four, eight, and 16, while complement transfer falls from 79/128 to 62/128,
9/128, and zero.  Cross-consumer report transfer follows the same curve:
7/64, 8/64, 34/64, and 62/64, while complement transfer falls from 45/64 to
33/64, 6/64, and zero.  Increasing the sparse cone to 100 atoms with 500 refinement steps
still transfers 0/32, versus 32/32 for full state and the complement.

\subsubsection{Cue timing}
The natural code is not created only by late-binding pressure.  Refitting the
basis exclusively on early-cue episodes and testing both conditions gives
512/512 early and 512/512 late transfers on Qwen, 384/384 and 376/384 on
OLMo-7B, and 320/384 and 295/384 on OLMo-32B.  Its complements transfer only
1/2,560 pooled actions.  This falsifies the strongest version of our
late-binding hypothesis: uncertainty about the eventual consumer is not
necessary for this reusable categorical geometry to exist.  A narrower claim
remains possible, since late binding may change the causal reliance or
localization of a code learned under both regimes, but geometry alone cannot
establish it.
The result is not confined to one layer or consumer.  Across all supported 32B
layers, the early-fitted basis transfers 719/768 actions, versus 754/768 for
full state, and its complement transfers 1/768.  Without refitting it also
redirects 463/512 Qwen, 384/384 OLMo-7B, and 245/384 OLMo-32B verbal reports, while
the corresponding complements transfer 21/512, 0/384, and 0/384.
The fully crossed direction is also positive: bases fitted only on early-cue
reports redirect 128/128 Qwen, 128/128 OLMo-7B, and 612/768 OLMo-32B actions,
versus 653/768 for the 32B full-state control, while their complements transfer
0/128, 0/128, and 1/768.
Direct geometry agrees under disjoint fitting episodes: across fitted layers,
the first seven principal correlations between early- and late-cue bases have
medians 0.966, 0.921, and 0.896 for Qwen, OLMo-7B, and OLMo-32B, and their lower
quartiles are 0.935, 0.877, and 0.850.  The eighth direction is much less
stable, as expected because eight categories have at most seven independent
pairwise contrasts.

\subsubsection{Depth, rank, and intervention strength}
A within-checkpoint depth control localizes the same transition: at layers 19, 20,
and 24, full-state transfer is 128/128, 107/128, and 0/128, while task-basis
transfer is 116/128, 81/128, and 0/128.  Vocabulary J-space transfers zero at
all three layers. The late null is interpreted only because the full-state
control is also null.
Cumulatively patching all three lens-supported layers removes seed-specific
localization as a concern: across six checkpoints, full state transfers
754/768 actions, vocabulary J-space 0/768, and its complement 750/768.  The
natural task basis transfers 708/768 while its complement transfers 2/768.
The full-vocabulary sparse cone also remains null cumulatively: it transfers
0/384, versus 378/384 for full state and 377/384 for the sparse complement.
A matched action-output Jacobian at every supported layer transfers 0/128,
versus 126/128 for full state, 123/128 for its complement, and 120/128 for the
natural task basis.  Thus its failure is not repaired by distributing the
intervention across depth.  Distributed input-conditioned and source--donor
tangent spaces transfer only 3/128 and 1/128, while their complements retain 127/128
and 118/128.
A rank sweep reveals the expected categorical capacity structure.  Qwen
transfer rises from 14.1, 25.4, 56.3, 80.1, 90.6, and 95.3\% at ranks
1--6 to 100\% at rank 7. OLMo rises from 3.5, 13.3, 27.0, 48.0, 68.4,
and 97.7\% to 100\%.  Seven is the maximum dimension of pairwise contrasts
among eight entity categories, consistent with the basis recovering a compact
categorical latent code.  The 32B scale control shows the same capacity curve:
transfer rises through 1.6, 7.0, 17.2, 37.5, 58.6, 76.6, and 91.4\% at
ranks 1--7, while complement transfer falls through 87.5, 61.7, 39.1, 17.2,
10.9, 0.8, and 0\%.

Intervention magnitude is not the explanation.  We scale only the selected
component while leaving full and complementary controls unchanged.  At
$2\times,4\times,8\times,16\times$, vocabulary J-space transfers respectively
0/64, 0/128, 3/256, and 2/128 Qwen actions, 0/64, 0/128, 0/192, and 0/128
OLMo-7B actions, and 0/128, 0/192, 2/192, and 5/128 OLMo-32B actions.  The
matched action-Jacobian counts at $16\times$ are 38/128, 12/128, and 16/128:
amplification reveals a partial Qwen output-tangent effect but not the missing
consumer-general component.  Natural task-basis transfer is already strong at
$1$--$2\times$ and declines under extreme scaling, confirming that the sweep
can detect oversteering rather than merely returning null interventions.

\subsubsection{Larger concept sets}
The result is not tied to the original eight nouns.  We train fresh adapters
on 16 disjoint single-token concepts, for which categorical contrasts can have
rank 15.  All four Qwen checkpoints pass the behavioral gate. Full state,
vocabulary J-space, its residual, the rank-15 natural basis, and the natural
complement transfer respectively 987, 7, 985, 914, and 50 of 1,024 actions.
The action-fitted basis transfers 344/512 reports, versus 468/512 for full state
and 1/512 for its complement.  Two of four OLMo-7B checkpoints pass the
fixed per-condition accuracy gate. One is an optimization failure and
one reaches only 83.6\% late-action accuracy, and neither is used causally.
On the two valid checkpoints the same counts are 447, 0, 445, 419, and 5 of
512 actions, plus 240/256 task-basis report transfers versus 256/256 full and
1/256 residual.  Full-vocabulary sparse fits remain near-null on one checkpoint
per family: 2/64 Qwen and 0/64 OLMo transfers, versus 64/64 and 53/64 for full
state and 63/64 and 53/64 for the sparse complement.
Matched action-output Jacobians also remain small: 4/128 Qwen and 2/128 OLMo
actions, versus 116/128 and 117/128 for full state and 111/128 and 116/128 for
their complements.  Early-cue fitting again works across cue and consumer:
rank-15 bases transfer 492/512 Qwen and 399/512 OLMo actions, leaving 5/512 and
0/512 in their complements. Without refitting they redirect 235/256 and
251/256 reports, with residual counts 2/256 and 0/256.

Capacity behaves as a categorical code rather than a binary success.  At
ranks 1, 3, 5, 7, 9, 11, 13, and 15, Qwen task-basis transfer rises through
8, 26, 49, 78, 89, 94, 103, and 108 of 128 actions, while complementary
transfer falls through 103, 84, 59, 32, 22, 9, 10, and 8.  OLMo transfer
rises through 0, 1, 7, 32, 55, 78, 87, and 96/128 while its complement falls
through 81, 62, 37, 19, 11, 2, 1, and 0/128.  Five independently sampled
rank-15 fitting sets give 527/640 Qwen and 487/640 OLMo transfers, with only
39/640 and 2/640 in their complements.  Early--late bases remain geometrically
similar: over per-layer principal correlations, the median (lower quartile) is
0.848 (0.698) for Qwen and 0.802 (0.628) for OLMo.

\subsubsection{Concept generalization and deterministic replay}
\label{app:generalization}
The natural basis is semantic rather than a universally transferable set of
coordinates.  Fitting on either half of the 16 concepts and testing verbal
reports on the disjoint half gives only 6/256 Qwen and 0/256 OLMo task-basis
transfers, versus 256/256 full-state transfer in both families.  Conversely,
a basis fitted directly from reports redirects 221/256 Qwen and 198/256 OLMo
independent-head actions, compared with 249/256 and 210/256 for full state, while
its complements redirect 18/256 and 0/256.  Thus cross-consumer reuse is
bidirectional when the concepts are shared, but it does not extrapolate to
unseen concept identities.

We additionally rerun four Qwen and four OLMo checkpoints after making every
adapter, action-head, episode, and basis initialization seed explicit.  Over
2,048 action interventions, full state transfers 1,958, vocabulary J-space 1,
and the J-residual 1,956.  The rank-15 natural basis transfers 1,768 overall, while
its complement transfers 201, almost entirely in early-cue Qwen trials.  In
the theoretically central late-cue condition the basis transfers 916/1,024,
versus 937/1,024 for full state, and its complement transfers 1/1,024.
Without report fitting, the same bases redirect 835/1,024 reports overall and
489/512 late-cue reports, with zero late-cue complement transfers.  One OLMo
checkpoint has perfect clean actions but only 62/128 late full-state transfers, but
we retain it, separating behavioral validity from intervention localization.

\subsubsection{Thirty-two-concept stress test}
We finally stress capacity with 32 fresh single-token concepts and rank-32
adapters. Of eight initial runs, two OLMo checkpoints pass the per-condition
behavioral gate. One Qwen checkpoint passes after a mixed-condition
continuation. Pooling these three, full state transfers 379/384 actions,
vocabulary J-space 5/384, its residual 377/384, the rank-31 natural basis
368/384, and the natural complement 12/384. The same action-fitted bases
redirect 167/192 reports, versus 190/192 for full state and 2/192 for the
complement. A late-only continuation rescues another plateaued Qwen run while
preserving both cue conditions, and it gives 0/128 J transfers versus 125/128
full, residual, and natural-basis transfers.

The causal code is compressed relative to the maximum categorical contrast
rank. On Qwen, task-basis transfer at ranks 3, 7, 11, 15, 23, and 31 is 24,
61, 106, 115, 114, and 115/128. On OLMo, ranks 1, 3, 7, 11, 15, 23, and 31
give 0, 12, 56, 106, 121, 126, and 126/128, while complementary transfer
falls from 112/128 to zero. Independent rank-31 OLMo bases each reproduce
126/128 transfer, and early--late bases have median principal correlation 0.864
(lower quartile 0.694).

The larger task also qualifies the concept-specificity boundary. Pooling both
directions of a 16-concept-fit / disjoint-16-concept-report split, the natural
basis transfers 70/256 Qwen and 127/256 OLMo reports, versus 252/256 and
251/256 for full state, while its complements transfer 10/256 and 107/256. Thus the
coordinates partially generalize to unseen identities, with markedly
different residual overlap across families. Full-vocabulary sparse J-space
remains near-null (1/64 Qwen and 0/64 OLMo, versus 64/64 full state in each).
Report-fitted bases redirect 115/128 Qwen and 126/128 OLMo actions.

\subsubsection{Cue-dependent output geometry}
Output-space dependence interacts with cue timing on Qwen. The matched action
Jacobian transfers 47/64 early actions and 7/64 late actions, versus 64/64 and
61/64 for full state, while its complement transfers 43/64 and 57/64. On OLMo it
remains near-null (2/64 early and 0/64 late). This model-specific interaction
is consistent with early effector-specific compilation, while the late-bound
component remains outside the local output tangent. A second independently fitted
Qwen action Jacobian reproduces 46/64 versus 8/64. Prompt-local and two-sided
tangents give 27/64 and 38/64 early transfer but only 7/64 and 9/64 late.
Conversely, the late-only-trained Qwen checkpoint that still solves both cue
conditions gives 0/128 action-Jacobian transfers. This training-history
contrast is suggestive rather than a paired causal estimate. At $16\times$
strength vocabulary J-space transfers 33/128 Qwen and 9/128 OLMo actions, still
far below 125/128 and 127/128 full-state transfer.

\subsubsection{Cross-checkpoint transport}
The basis need not use identical coordinates across independently trained
checkpoints.  A Qwen seed-50 basis transfers 768/768 actions on three other
continuation checkpoints and leaves 0/768 in its complement, and across two of
those targets it also redirects 235/256 reports, with 3/256 residual transfer.
In contrast, an
OLMo-32B seed-0 basis transfers only 131/640 actions across five independently
trained adapters, versus 626/640 for full state, while its complement transfers
277/640.  Five additional cyclic source--target pairs give 250/640 task-basis,
626/640 full-state, and 167/640 residual transfers.  This is not a generic
OLMo failure: an OLMo-7B seed-60 basis transfers 506/512 actions on two other
seeds and leaves 0/512 in its complement.  Five 32B sources applied to the
same seed-0 target transfer 297/640, versus 640/640 for full state, confirming
that the effect is not driven only by unusually weak targets.  Thus consumer
and cue invariance can coexist
with checkpoint-level rotation, especially when adapters are independently
trained rather than continuations of one common state.
}

\long\def\additionalresultdetails{%
\subsubsection*{Mask bypass control}
The result is not an attention-mask bypass.  We additionally prevent every
post-memory query from attending to the \texttt{[MEM]} span. Ordinary clean
accuracy is 2,048/2,048 on four Qwen checkpoints and 2,046/2,048 on four
OLMo-7B checkpoints, but memory-channel ablation leaves only 263/1,024
(25.7\%) and 312/1,024 (30.5\%) actions correct, respectively (four-way chance
is 25\%).  Full-state patches transfer 2,048/2,048 and 934/1,024 actions in the
same audit, so the intervention remains effective when the retained state is
available.  At 32B scale, clean accuracy remains 768/768 and ablation leaves
188/768 actions (24.5\%), while full-state transfer reproduces 653/768.
The dependence is consumer-general: clean verbal reporting is 512/512 per
smaller-model family, but memory ablation leaves 72/512 Qwen reports (14.1\% versus
12.5\% chance) and 43/512 OLMo-7B reports (8.4\% versus 6.25\% chance). At 32B,
384/384 reports are clean and only 31/384 (8.1\%) survive ablation.
A matched-width control instead blocks a non-memory span immediately before
the evidence, and it preserves 256/256 Qwen and 254/256 OLMo-7B actions and all
512 reports.  The collapse is therefore specific to the retained-state
channel, not generic removal of attention to a short span.  At 32B the same
control preserves all 192 actions and all 384 reports across six checkpoints.

\subsubsection*{Nonlinear consumers}
The dissociation is not a linear-head artifact.  Replacing the independent
consumer with a two-layer MLP gives Qwen full/J/task transfers of
512/0/512 out of 512, and OLMo-7B transfers of 466/1/401 out of 512.
Memory ablation again approaches chance, while the matched-width control
preserves 1,023/1,024 pooled actions.
The MLP consumer's own corpus-averaged output Jacobian transfers only 9/512
Qwen and 14/512 OLMo-7B actions, while its orthogonal complement retains 498/512
and 454/512, compared with full-state transfer of 512/512 and 466/512.
Vocabulary J-space transfers only 1/1,024 pooled actions in these runs.  The
output-tangent failure therefore generalizes beyond both a linear readout and
the language head.
Prompt-local MLP tangents transfer 43/256 Qwen and 7/256 OLMo-7B actions, and
source--donor tangent unions improve this only to 70/256 and 10/256.  Their
local complements retain 237/256 and 226/256, versus full-state transfer of
256/256 and 231/256.  Natural task bases transfer 256/256 and 203/256 on the
same examples, ruling out corpus averaging as the primary explanation.
At $4\times$ across four checkpoints, Qwen vocabulary-J/action-J/full transfers
are 0/199/1,024 of 1,024. OLMo-7B gives 1/261/933.  Stronger action-output
steering helps, but remains far below the reusable full state while language
J-space stays effectively null.
At $2\times$, Qwen vocabulary-J/action-J/full/natural counts are
0/13/1,024/1,010. OLMo-7B gives 1/144/933/936.
At 32B, six MLP consumers give 322/384 full-state, 0/384 vocabulary-J, and
268/384 natural-basis transfers.  Memory ablation leaves 97/384 actions
(25.3\%, four-way chance), whereas the matched-width control preserves
384/384.  These conservative totals include one layer-24 checkpoint where
even full-state transfer is only 21/64. We separately test it at layer 20.
Without report fitting, the same action bases redirect 418/640 held-out
verbal reports and their complements 0/640, versus 493/640 for full state.
Excluding one weak report site gives 392/512 basis versus 458/512 full.
Conversely, report-fitted bases redirect 518/640 nonlinear actions and their
complements 0/640, versus 597/640 full-state and 0/640 vocabulary-J transfer.
The natural geometry is therefore bidirectionally reusable at 32B.
Early-cue action bases likewise redirect 288/320 actions and 405/640 held-out
reports, with zero transfers in both complements (full state: 301/320 and
493/640).  Late binding is not required to create the nonlinear shared code.
Symmetrically, early-cue report bases redirect 581/640 nonlinear actions, with
0/640 in the complement and 597/640 full-state transfer.  The geometry is
neither consumer-specific nor late-cue-specific.

\subsubsection*{Rank and sample curves}
At ranks 1,2,3,4,5,7, nonlinear 32B basis transfer rises
2,8,20,47,73,117/128 while residual transfer falls
111,79,48,22,13,0/128.  With rank seven, 2,4,8,16,64 fitting examples yield
4,12,72,88,117/128.  The reusable basis is compact and sample-efficient.
Seven disjoint rank-7 fits across five active checkpoints transfer 752/896
actions, their complements 0/896, and full state 853/896, demonstrating
stability across checkpoint and fitting-set variation.
Across checkpoints, 2,4,8,16 fitting examples yield
20/384,62/512,273/512,370/512 basis transfers, while complements fall to
224/384,177/512,28/512,8/512.  The sample curve is not seed-specific.

\subsubsection*{Random and PCA baselines}
Across six equal-rank isotropic controls, random space transfers 0/768 and its
complement 723/768, while the matched natural basis transfers 634/768 and its
complement 0/768 (full state: 725/768).  Generic low-rank steering is not
sufficient.
The same specificity holds across consumers.  Pooling four checkpoints from
each family, action-fitted natural bases redirect 1,331/1,536 held-out verbal
reports, whereas equal-rank random bases and vocabulary J-space each redirect
0/1,536.  Natural complements retain only 28/1,536 transfers, while random
complements retain 1,487/1,536, matching 1,486/1,536 full-state transfer.
The reverse direction is equally specific: report-fitted natural bases
redirect 650/768 independent actions, versus 1/768 for both equal-rank random
bases and vocabulary J-space.  Natural complements retain 15/768 transfers, while
random complements retain 715/768, identical to full-state transfer.
An unsupervised task-conditioned activation-PCA control recovers much, but not
all, of this geometry: at equal rank it redirects 571/768 actions and 549/768
reports, versus 650/768 and 679/768 for counterfactual bases.  PCA complements
retain 44/768 actions and 48/768 reports, versus 15/768 for natural
complements.  The gap is largest at 32B (PCA/natural: 127/197 actions and
123/221 reports of 256).  On two 32B checkpoints, PCA aligns at
0.984--0.999 with the first five natural dimensions but only 0.017--0.150 with
the final two.  The reusable code is therefore a dominant task variance
factor, though counterfactual fitting isolates additional causal dimensions.
PCA is not merely recovering vocabulary J-space: maximum J--PCA canonical
correlation is 0.239 for Qwen, 0.246 for OLMo-7B, and 0.147 for OLMo-32B.
Rank curves sharpen this distinction.  Qwen natural/PCA action transfer is
11/0, 15/0, 52/20, 60/53, and 64/63 of 64 at ranks 1,2,4,6,8. OLMo-7B gives
4/0, 14/3, 48/30, 61/55, and 64/63 at ranks 2,4,8,12,16.  At 32B the
rank-1,2,3,5,7 curve is 1/0, 5/0, 11/1, 38/13, and 57/35, with the gap
replicated on a second checkpoint.  Counterfactual fitting prioritizes the
causal factor, whereas PCA spends early dimensions on other variance.
The pattern is not late-cue-specific.  Early-action-fitted natural/PCA bases
redirect 661/556 of 768 reports (J-space: 0), and early-report-fitted bases redirect
647/563 of 768 actions (J-space: 1).  Natural complements retain only 11 and
10 transfers, respectively.  Thus cue uncertainty is not required to create
the consumer-general geometry or PCA's partial approximation.

\subsubsection*{Dose and amplification}
Qwen random/full/natural transfer is 0/1,024/1,023 of 1,024. OLMo-7B gives
1/933/831.  At both $4\times$ and $16\times$ on two 32B checkpoints, random
space remains 0/256 versus 252/256 full-state transfer.
Across two smaller-model seeds, random transfer at $4\times$/$16\times$ is
0/1 of 512 Qwen actions and 0/0 of 512 OLMo actions, and full-state counts are
512 and 447 at both doses.
In a separate 32B follow-up that tests the weak layer-24 checkpoint at layer
20 instead, the MLP consumer's own output Jacobian transfers 1/384 actions,
versus 314/384 for that run's full-state control, 310/384 for its complement,
and 264/384 for the natural basis.  Excluding the layer-20 null site gives
301/320 full, 1/320 Jacobian, and 298/320 complement transfers.
Across five active 32B sites, prompt-local and source--donor tangent unions
each transfer 3/160 actions, versus 149/160 full-state and 124/160
natural-basis transfer.  The local tangent complement retains 149/160.
At $16\times$ strength on these sites, vocabulary J-space transfers 1/320 and
the action-output Jacobian 40/320 actions, versus 301/320 for full state.
The oversteered natural basis transfers 132/320, so the dose is behaviorally
potent rather than uniformly ineffective.
At the closer $2\times$ match, full state and the natural basis transfer
597/640 and 598/640 actions, whereas vocabulary J-space transfers 0/640 and the
nonlinear action-output Jacobian 3/640.  The null is therefore not explained
by insufficient component magnitude.
At $4\times$, the corresponding counts are 597/0/15/478 for
full/vocabulary-J/action-J/natural-basis transfer.  Thus output-tangent efficacy
increases only modestly as the natural causal code becomes oversteered.
At $8\times$ they are 597/0/33/328.  Across the full dose curve, output
tangents never approach full-state transfer, while the natural code peaks
near its native magnitude and degrades smoothly under oversteering.

\subsubsection*{Cue timing}
Late binding is not required to create the natural code.  Bases fitted only on
early-cue episodes transfer strongly in both cue conditions and both consumer
directions. On all supported 32B layers, an early-action-fitted basis transfers
719/768 actions and its complement 1/768.  Under disjoint fitting episodes,
the first seven early--late principal correlations have median 0.966, 0.921,
and 0.896 for Qwen, OLMo-7B, and OLMo-32B.  Thus late binding can modulate
reliance on a shared code, but is not necessary for the geometry to emerge.

\begin{table}[tb]
    \caption{An action-fitted natural task basis transfers both the independent
    action and verbal report.  Action-fitted bases are never refit on report data.}
    \label{tab:cross-effector-task}
    \centering
    \begin{tabular}{lrrrr}
        \toprule
        & \multicolumn{2}{c}{Independent action} &
          \multicolumn{2}{c}{Verbal report} \\
        Model & Full & Task basis & Full & Task basis \\
        \midrule
        Qwen3-4B & 1,024/1,024 & 1,024/1,024 & 512/512 & 457/512 \\
        OLMo-3-7B & 768/768 & 768/768 & 384/384 & 384/384 \\
        OLMo-3.1-32B & 653/768 & 555/768 & 305/384 & 255/384 \\
        \bottomrule
    \end{tabular}
\end{table}

\subsubsection*{Additional controls}
The result is not induced by J-suppression: on four jointly trained,
unsuppressed Qwen checkpoints, corpus and input-conditioned action Jacobians
transfer only 4/512 and 12/512 actions, respectively, versus \medFullLate{} for the
full state, while their complements retain 430/512 and 434/512.

Finally, as a
positive control, J-coordinate swaps at the layer-32 final-answer position
redirect 90/128 late verbal reports at strength 2, 124/128 at strength 4, and
128/128 at strength 16. Thus the method detects strong J-space causality at a
vocabulary-facing site even though it finds none at the earlier memory position.

Exact-checkpoint refits, refined sparse decompositions, joint training, and
direct J-energy suppression preserve the dissociation, and in the suppression
runs, the model retains the causal non-J path while vocabulary alignment
reappears toward output.  Appendix~\ref{app:optimization} reports these
controls and their causal depth profiles.

}

\long\def\optimizationdetails{%
As an optimization robustness check, we refine nonnegative coefficients on
the support selected by gradient pursuit using up to 1,000 projected-gradient
steps. Across pretrained and task-refit Qwen lenses, $k\in\{25,100\}$, and an
OLMo public lens, the refined sparse component still transfers zero late
reports and zero late actions in every tested cell (192 examples per consumer
in aggregate). Reconstruction reaches approximately 9.1\% in the strongest
Qwen refit condition. This excludes failure to re-optimize coefficients on the
selected support, though not failure to find the globally optimal support.

We further train the LoRA adapter and independent action effector jointly,
without ever supervising language action tokens. Four of eight optimization
seeds learn both consumers, and four learn verbal report but remain near chance on
action and are retained as optimization failures rather than analyzed
causally. Unlike the original bottleneck adapters, successful joint models do
not have a single causally sufficient memory layer: isolated patches at eight
sampled depths transfer no actions. Cumulative patching reveals a distributed
readout. Patching donor memory across layers 20--23 is sufficient, and across
the four successful checkpoints full state transfers \medFullEarly{} early and
\medFullLate{} late actions. The cumulative non-J residual exactly matches both
counts, while cumulative entity J-subspace patches transfer 0/1,024 actions.
Clean and donor accuracy are 100\% in every included cell. Thus joint training
does not recover effector invariance. It changes the intervention needed to
identify the causal path from a single-layer to a short depth-spanning patch.

\subsubsection{Optimization can bypass the entity J component}

We next penalize the fraction of memory activation energy in the entity
J-subspace at layer 16 during joint training. Initializations and episode
streams are deterministically paired across J-penalty, matched-rank random
penalty, and unpenalized conditions for three seeds. All three J-penalized
models learn the independent action, compared with two random controls and no
unpenalized controls under the same final-loss gate. With only three seeds, we
treat this optimization difference as descriptive rather than evidence that
the penalty improves learning.

The J-penalized models retain 186/192 early and 192/192 late held-out verbal
reports, together with 372/384 early and 381/384 late independent actions.
Their held-out entity-J energy at layer 16 averages 0.0035\% of activation
energy, versus 0.841\% in paired unpenalized models and 0.546\% in successful
random-penalty controls, a 242-fold reduction from the unpenalized condition.
Nevertheless, cumulative full-state patches through layers 20--23 transfer
375/384 early and 380/384 late actions. The non-J residual exactly preserves
those effects, whereas entity-J patches transfer only 2/384 and 1/384.

To remove the from-scratch optimization confound, we also continue training
from a checkpoint that already solves both consumers perfectly. We penalize
entity-J energy directly at causal layer 20 and compare with random-space
continuations from the identical adapter and action head. Across four
deterministic continuation streams, all J-penalized models retain perfect
held-out reports. Their held-out entity-J energy at layer 20 is
1,276--4,910-fold lower than in the paired random controls. Yet full and non-J
cumulative patches through layers 20--23 each transfer 640/640 pooled actions,
while entity-J patches transfer 0/640. An already learned causal path can
therefore remain functional under direct optimization pressure to avoid its
entity-J coordinates.

This direct rerouting result replicates across architectures. Three
OLMo-3-7B continuations reduce held-out entity-J energy at layer 18 to
0.00087\%, versus 0.483\% in successful matched-random continuations and
0.517\% before continuation, a 556-fold targeted reduction. They retain
384/384 reports and 768/768 clean independent actions. The public OLMo lens is
fitted every third layer, so cumulative causal patches use exactly supported
layers 12, 15, 18, and 21. Full and non-J patches transfer 384/384 early and
383/384 late actions, while entity-J patches transfer 0/768.

Finally, we refit 100-prompt lenses on the exact suppressed checkpoints. The
Qwen refit recovers 295 times more entity-J energy at layer 20 than the frozen
lens (0.0789\% versus 0.00027\%), but refit-J patches still transfer 0/256
actions while full and refit-non-J patches transfer 256/256. The refit is not
inert: at the layer-31 output position it redirects 37/64 late reports at
$\alpha=4$, 27/32 at $\alpha=8$, and 32/32 at $\alpha=16$. The OLMo refit
recovers 20 times more target-layer J energy (0.0191\% versus 0.00096\%), yet
refit-J patches transfer 0/256 while full and residual transfer 256/256.
Optimization therefore rotates new output-sensitive directions into view
without making them the causal memory path.

The conclusion also survives the broader sparse-cone definition of J-space,
rather than only the entity-token subspace.  We decompose and patch the full
memory span cumulatively across the causal path, fitting a separate
nonnegative $k=25$ vocabulary decomposition at every supported layer.  Across
four Qwen continuations, full-state patches transfer 512/512 in each binding
condition and sparse-residual patches transfer 512/512 early and 511/512 late, while
sparse J-space transfers 0/512 early and 2/512 late.  The exact-checkpoint Qwen lens explains 5.3--7.7\% of the
activation-difference variance over layers 20--23.  Increasing to $k=100$
with 500 coefficient-refinement steps raises this to 7.0--10.0\% but still
gives 0/64 sparse-J transfers while full and residual patches give 64/64.
Across three OLMo continuations, cumulative patches at all supported causal
layers (12, 15, 18, and 21) give 384/384 early and 383/384 late transfers for
both full state and residual and 0/768 for sparse J-space.  Thus the bypass is not an artifact of
testing only named entity directions or only a single layer.

Depth profiles constrain the interpretation. Suppression is largest at the
target layer. By layer 20 the reduction ranges from 1.2-fold against a
behaviorally successful random control to 19-fold against its unpenalized
counterpart. J alignment rises again after layer 24 and can exceed the random
control near the output. The model therefore bypasses the entity J-subspace
for the causal memory path while retaining later vocabulary-facing
conversion. This does not establish avoidance of the entire full-vocabulary
sparse J-space at every depth or task position. It establishes avoidance
along the experimentally localized memory path.

}

\clearpage
\appendix
\appendixcontents

\section{Glossary}
\label{app:glossary}

Our vocabulary is drawn from causal mediation analysis and from the global-workspace
literature. We collect it here because several terms are used in narrower senses than
either field's default.

\paragraph{The task.}
\begin{description}[leftmargin=1.2em,itemsep=1.5pt,topsep=2pt]
    \item[Consumer] A downstream computation that reads a hidden state and turns it
    into behavior. The main experiments use two (Section~\ref{sec:confirmatory} adds two more): the \emph{report} consumer, whose output is the entity
    name in vocabulary space, and the \emph{action} consumer, whose output is an
    arbitrary symbol. A global workspace is a state that all consumers can read.
    \item[Effector] An action consumer implemented as a separate output head rather
    than as next-token prediction, so that its output space shares no basis with the
    vocabulary. Trained jointly with the model (the mediation setting) or bolted onto a
    frozen model (availability).
    \item[Effector invariance] Our criterion. A candidate workspace subspace is
    effector-invariant if intervening on it changes every consumer's behavior, not
    just the vocabulary-facing one.
    \item[Late binding] Storing content before the consumer that will use it is known.
    \textsc{LateBind} enforces this by revealing the cue only after the memory span.
    \item[Memory span, \texttt{[MEM]}] The token positions at which the entity must be
    written down. Under our mask these are the only positions post-cue computation can
    attend to that carry entity information.
    \item[Bottleneck] The attention mask that removes the evidence tokens from every
    post-cue position, making the memory span the sole causal path to the entity.
    \item[Episode-randomized] Re-drawn per episode, so the mapping cannot be memorized
    and must be computed from the retrieved entity.
\end{description}

\paragraph{The causal machinery.}
\begin{description}[leftmargin=1.2em,itemsep=1.5pt,topsep=2pt]
    \item[Interchange intervention (transplant, patch)] Replacing a state, or its
    projection onto a subspace, with the value that state took on a different input.
    \item[Source, donor] The \emph{source} episode is the input being edited; the
    \emph{donor} is the counterfactual episode supplying the replacement value.
    \item[Counterfactual transfer] Our primary outcome measure: the fraction of patched
    source episodes after which the consumer produces the donor's correct answer
    rather than the source's. This is a behavioral criterion, not a decoding one.
    \item[Component vs.\ complement] With subspace basis $B$, the component
    intervention edits $BB^\top h$ and the complement intervention edits
    $(I - BB^\top) h$. A behavior is mediated by $B$ only if the component suffices. If
    the complement suffices instead, the information lies outside $B$.
    \item[Full-state control] Replacing $h$ entirely. It upper-bounds what any
    subspace intervention could achieve and validates the site.
    \item[Mediation] The trained model's behavior actually flows through the tested
    subspace. Established by intervention on the model as trained. This is an
    operational level of evidence, not the direct and indirect effect decomposition
    of causal mediation analysis.
    \item[Availability] The information is recoverable from the state by \emph{some}
    reader. Established by training a new reader on a frozen model, which shows what
    could be used, not what was used.
    \item[Sufficiency, necessity] Whether editing a subspace alone changes behavior, and
    whether removing it alone abolishes behavior.
    \item[Site validity] Evidence that a chosen layer and position can carry the effect
    at all, via a positive control that succeeds there.
\end{description}

\paragraph{The candidate spaces.}
\begin{description}[leftmargin=1.2em,itemsep=1.5pt,topsep=2pt]
    \item[J-space, J-lens] The row space of the output Jacobian $J = \partial
    \text{logits} / \partial h$, and the readout that projects hidden states through
    it. Vocabulary-aligned by construction: it is defined by how the state maps to
    tokens.
    \item[Output tangent] A single row of $J$, i.e.\ the direction along which $h$
    moves one logit. Two-sided tangents difference the Jacobian at two inputs.
    \item[Entity J-subspace] The span of J-derived directions for the entity set,
    the workspace candidate under test.
    \item[Counterfactual (task) basis] Directions fitted from the differences between
    matched states that differ only in the entity. Task-derived, not vocabulary-derived.
    \item[Class-mean basis] Directions given by per-entity mean states. The simplest
    task-derived alternative.
    \item[Sparse cone] A nonnegative, $k$-sparse reconstruction of the state in a
    dictionary, used to test whether sparse coordinates rather than dense subspaces
    carry the information.
    \item[Reconstruction residual] What a basis fails to explain, and large residuals mean
    a negative result may reflect a poor fit rather than an absent representation.
    \item[Canonical correlations, principal angles] How much two subspaces overlap.
    Used to show the task basis is not a rotation of J-space.
    \item[Dose, amplification] Scaling the transplanted component by $\alpha > 1$ to
    rule out that the effect was merely too small to see.
\end{description}

\section{Additional related work}
\label{app:related}

Our patches are interchange interventions: we replace part of a hidden state
with the value it took on a different input, and ask whether behavior follows
the replaced value \citep{geiger2021causal,meng2022locating}. Because the
replacement values come from real forward passes, this avoids the off-manifold
concern that arises with arbitrary steering vectors. The distinction between
information that is decodable and information that is causally used follows
work showing that probes and concept-removal methods can misidentify the
features a model relies on \citep{kumar2022probing,belrose2023leace}. Relative
to that work, the held-out-consumer criterion does not ask whether a feature
is used at all, but whether a subspace defined by one output controls a
consumer that played no part in defining it. Unlike a tuned lens
\citep{belrose2023tuned}, which fits an affine map per layer to the final
logits, the Jacobian lens linearizes the remaining layers around real states,
so its directions already account for downstream transformation; the
no-report paradigms of consciousness science \citep{tsuchiya2015} supply the
template for measuring a stored state through a consumer other than the
verbal one.

\section{Full method and protocol details}
\label{app:method-details}

\subsection{Primary training and evaluation protocol}
The primary model is Qwen3-4B-Instruct-2507. We train six bottleneck adapters
for 1,000 steps with batch size 8, AdamW learning rate $2\times10^{-4}$, and
rank-16 LoRA on attention and MLP projections in bfloat16 on NVIDIA B200 GPUs.
Training seeds are disjoint from all evaluation seeds. The OLMo-3-7B and
OLMo-3.1-32B replications use six adapters per family plus two matched
no-bottleneck controls. Behavioral gates use exact teacher-forced sequence
accuracy over 1,024 held-out episodes per seed. Every central report
intervention is evaluated by free greedy generation from the patched model,
with exact normalized-answer matching and no gold answer prefix. Independent
actions are argmax predictions from the effector. Episode-pooled numerators are
descriptive rather than independent replications.

Full natural-state transplants are scanned by layer to localize where memory
states can still redirect later consumers. Four Qwen seeds with a post-hoc effector
share a causal window near layers 16--17, and one occurs at 21--22. Layer 16 is
fixed for the four-seed confirmation rather than selected per example. Jointly
trained trunks localize differently and require a depth-spanning patch, so
layer indices are not compared across regimes.

\subsection{Full candidate-space definitions}
For layer $\ell$, let $D_\ell\in\mathbb{R}^{|V|\times d}$ contain every
vocabulary J-lens direction. The full-vocabulary sparse construction uses
nonnegative gradient pursuit \citep{blumensath2008,nanda2024} to approximate
\begin{equation}
    \hat c\approx\arg\min_{c\geq0,\ \lVert c\rVert_0\leq25}
    \lVert h-D_\ell^\top c\rVert_2,
    \qquad \hat h^J=D_\ell^\top\hat c.
\end{equation}
We transplant $\hat h_d^J-\hat h_s^J$ or its matched reconstruction residual.
Because the cone fit is nonlinear and approximate, that residual is not an
orthogonal complement to the union of sparse cones. Robustness analyses use
$k=100$ and up to 1,000 projected-gradient refinement steps.

For the independent consumer, the matched output-oriented basis spans
corpus-averaged gradients of the four action logits $a_k$ with respect to the
same memory state,
\begin{equation}
    B^{\mathrm{act}}=\operatorname{orth}
    \left(\left\{\mathbb{E}_x\nabla_{h_\ell(x)}a_k(x)\right\}_{k=1}^{4}\right).
\end{equation}
We also test prompt-local gradients, two-sided source--donor tangents, and their
union. The task basis stacks every memory-token row from held-out donor--source
differences before taking the right singular vectors. Fitting pairs,
evaluation pairs, prompt templates, randomized mappings, and the held-out
evaluation consumer are disjoint.

\subsection{Frozen-checkpoint availability assay}
At layer $\ell$, both frozen-model consumers receive the same state $h_\ell$.
The vocabulary consumer scores entity unembeddings. Only after $h_\ell$ is
fixed does the action consumer receive a newly permuted entity-to-action matrix
$C_i$ and predict $a_i=f_\theta(h_\ell)C_i$, where $f_\theta$ is trained after
the transformer is frozen and shares no weights with the unembedding. We remove
candidate J, raw-unembedding, and equal-rank random components and perform
natural swaps $h_s+(h_d-h_s)BB^\top$. Each intervention is scored twice:
whether vocabulary readout follows the donor and whether the randomized action
continues to follow the recipient. These results establish availability only.

\subsection{Natural-prose protocol}

Each episode instantiates one of six passage templates with two single-token
entities. The passage makes the first entity the object a named person keeps;
the matched donor reverses the kept and discarded entities while preserving
the person, template, property, and letter assignment. Transfer means that the
patched execution gives the donor answer. Episodes on which either clean
execution is wrong are excluded and counted explicitly. We report raw
numerators and denominators by model, consumer, layer, and component; no
layers or models are pooled.

The preregistered positive-control scan tests layers 16, 24, 32, 40, 48, 56,
and 64 with 64 episodes and selects the earliest layer at which full-state
name and letter transfer both reach approximately 80\%. Main runs use 256
episodes and fit the rank-seven entity class-mean basis on 128 disjoint
episodes.

Memory-token lenses are fitted separately for Base and Instruct from 16
disjoint WikiText prompts, as four shards of four prompts merged afterwards,
with 64-token windows and Jacobian dimension batches of 32. One pair of lenses
covers source layers 16 and 24; a second pair, fitted before any later-layer
intervention was inspected, covers layers 48 and 64. Readability is measured
by ranking the kept entity among the eight candidate J coordinates at the
patched token. The readout control patches the final prompt token, immediately
before the first answer token, at source layers 72 and 76. Instruct uses a
16-prompt lens fitted blind on Instruct by the same shard protocol. The only
other lens covering these layers is the 96-prompt lens of the
frozen-checkpoint assay (Appendix~\ref{app:details}), which was fitted on
Instruct; no Base-fitted lens was run at the readout. The Base J columns
therefore use a lens from the sibling checkpoint, and the lens-free
unembedding basis gives the same layer-76 split in Base (256/256 and 0/256).
On Instruct, the first-eight-prompt lens and the 96-prompt lens give the same
layer-76 counts as the 16-prompt lens (255, 256, 0;
Table~\ref{tab:natural-readout}).

Continuations are graded by which item the generated sentence is about: kept,
discarded, both, or neither. A human annotator, shown only the passage and the
sentence and blind to model and patch mode, graded all 1{,}536 full-state,
class-mean, and unembedding continuations (256 episodes, two models). The
instructions asked for the item the sentence is about in meaning, so a synonym
or pronoun counts and an item mentioned only as given away does not. A keyword
grader agrees with the annotator on 1{,}528/1{,}536; its misses are synonyms
such as ``candlestick holder'' and ``her new furry friend''. The two complement
cells and the clean-continuation eligibility check use the keyword grader, and
an episode counts as transferred when the patched continuation is about the
discarded item.

\section{Additional experimental details}
\label{app:details}

\begin{table}[H]
    \caption{Diagnostic controls for the zero J result at the memory
    position. Each row gives a way the zero could be an artifact, the control
    that tests it, and the counterfactual transfers of the J component against
    the full state or its complement. The final-layer J patch is at $16\times$
    strength; Table~\ref{tab:controls} gives the complete counts.}
    \label{tab:main-controls}
    \centering
    \footnotesize
    \setlength{\tabcolsep}{3.5pt}
    \begin{tabular}{@{}llll@{}}
        \toprule
        Possible artifact & Control & J & Full / complement \\
        \midrule
        Wrong layer or position & full-state patch at the same site, layers 20--23 & 0/1,024 & 883/1,024 \\
        Lens fitted to the wrong model & lens refit on the exact checkpoint under the mask & 0/1,024 & 1,024/1,024 \\
        Subspace too narrow & full-vocabulary sparse fit, $k{=}100$ & 0/64 & 64/64 \\
        Patch too weak & J component amplified to $16\times$ & $\leq$5/128 & 125/128 \\
        Patch too local & all causally supported layers at once & 0/768 & 754/768 \\
        Wrong output map & Jacobian of the action logits (Section~\ref{sec:controls}) & $\leq$25\% & 85--100\% \\
        Patching procedure inert & same patch of each output space at the final layer & 128/128 reports & 256/256 actions \\
        \bottomrule
    \end{tabular}
\end{table}

\subsection{Flexible reuse of J content after adaptation}
\label{app:gurnee-replication}

The flexible-generalization assay of \citet{gurnee2026} asks whether a
concept stored in J-space is reused by several downstream functions at once:
if the J component of one concept is replaced by that of another at the layers
where the concept is held, the answers to several factual questions about it
should all follow the donor. We replay the released prompts for this assay on
Qwen3-4B-Instruct-2507 Base and on eight \textsc{LateBind} adapters
reconstructed from the training recipe with seeds 120 to 127. The adapters
are fresh deterministic reconstructions, not the exact checkpoints of
Section~\ref{sec:mediation}. Seed 123 was unstable after the common
1{,}000-step schedule and was continued for 150 steps at learning rate
$2\times10^{-5}$ before evaluation. Three functions whose expected answers are
multi-token under this tokenizer were excluded uniformly, leaving 156 ordered
concept swaps.

The intervention was calibrated on Base and frozen before any adapter was
evaluated. Exchanging raw J coordinates failed the Base positive control, at
most 1/72 eligible trials across a scale sweep. Replacing the source component
within the span of the two concepts' J directions with the donor component
transfers 31/72 trials over layers 16 to 23, 37/72 over layers 24 to 31, and
39/72 over their union, which we fixed as the intervention. A trial is
eligible when the clean source prediction is correct, so denominators differ
slightly across checkpoints; counts are therefore reported raw rather than
pooled. Readability is the number of 640 probe positions at which the lens
ranks the stored concept first.

\begin{table}[h]
    \caption{Flexible J reuse on Qwen3-4B before and after \textsc{LateBind}
    adaptation. Adaptation changes neither the number of swaps that follow the
    donor nor J readability.}
    \label{tab:gurnee}
    \centering
    \footnotesize
    \begin{tabular}{lrrrr}
        \toprule
        Checkpoint & Eligible / 156 & Donor transfer & Source retained & J top-1 / 640 \\
        \midrule
        Base & 72 & 39 & 20 & 481 \\
        seed 120 & 75 & 40 & 23 & 467 \\
        seed 121 & 78 & 39 & 28 & 473 \\
        seed 122 & 81 & 39 & 27 & 481 \\
        seed 123 (recovered) & 69 & 39 & 15 & 468 \\
        seed 124 & 81 & 39 & 21 & 473 \\
        seed 125 & 78 & 39 & 27 & 481 \\
        seed 126 & 78 & 39 & 24 & 483 \\
        seed 127 & 75 & 39 & 23 & 475 \\
        \bottomrule
    \end{tabular}
\end{table}

The donor-transfer count is nearly constant across checkpoints while the
eligible denominator moves with factual accuracy because the same 39 trials
transfer in every adapter; seed 120 adds one further trial. The assay
establishes flexible causal reuse after adaptation. It does not test
persistence of J content across long reasoning chains.

The released code will contain the causal mask, full prompt generator,
optimizer settings, model and lens hashes, exact per-seed summaries, and code
used to aggregate paired intervention outcomes. Large run artifacts and fitted
lenses are archived separately in the project artifact store.

\subsection{Coverage, lenses, splits, and seeds}

Table~\ref{tab:coverage} gives per-family checkpoint coverage and
Table~\ref{tab:checkpoint-audit} the per-checkpoint layers, ranks, and
clean/full transfer behind Figure~\ref{fig:checkpoint-transfer}.

\begin{table}[ht]
    \caption{Experimental coverage. ``Core'' is the checkpoint-level nonlinear
    cross-readout comparison in Figure~\ref{fig:checkpoint-transfer}, and sparse-J
    aggregates use six checkpoints per family. Extended tasks apply a fixed
    85\%-per-condition behavioral gate before causal analysis, and fractions are
    retained/attempted checkpoints.}
    \label{tab:coverage}
    \centering
    \small
    \begin{tabular}{lrrrrr}
        \toprule
        Model & Params. & Sparse J & Core & 16-concept & 32-concept \\
        \midrule
        Qwen3-Instruct & 4B & 6/6 & 4/4 & 4/4 & 1/4 \\
        OLMo-3-Instruct & 7B & 6/6 & 4/4 & 2/4 & 2/4 \\
        OLMo-3.1-Instruct & 32B & 6/6 & 4/4 & n/a & n/a \\
        \bottomrule
    \end{tabular}
\end{table}

\begin{table}[ht]
\centering
\small
\caption{Core checkpoint audit. All 12 checkpoints pass the behavioral gate
and are retained in Figure~\ref{fig:checkpoint-transfer}. Layers were localized
on disjoint full-state scans, and the table reports late-action clean/full transfer.
The Qwen lens is exact for seed 3603 and shared within its continuation family, while
exact-checkpoint refits are separate robustness runs.}
\label{tab:checkpoint-audit}
\begin{tabular}{llrrrrl}
\toprule
Model & Seed & Layer & Basis rank & Clean & Full & Lens \\
\midrule
Qwen-4B & 3603 & 20 & 8 & 1.00 & 1.00 & adapted refit \\
Qwen-4B & 3611 & 20 & 8 & 1.00 & 1.00 & family refit \\
Qwen-4B & 3622 & 20 & 8 & 1.00 & 1.00 & family refit \\
Qwen-4B & 3630 & 20 & 8 & 1.00 & 1.00 & family refit \\
OLMo-7B & 3601 & 12 & 16 & 1.00 & 1.00 & public \\
OLMo-7B & 3612 & 12 & 16 & 1.00 & 0.44 & public \\
OLMo-7B & 3623 & 12 & 16 & 1.00 & 0.81 & public \\
OLMo-7B & 3633 & 12 & 16 & 0.97 & 1.00 & public \\
OLMo-32B & 3700 & 19 & 8 & 1.00 & 1.00 & base refit \\
OLMo-32B & 3703 & 20 & 8 & 1.00 & 0.91 & base refit \\
OLMo-32B & 3714 & 20 & 8 & 1.00 & 0.53 & base refit \\
OLMo-32B & 3715 & 19 & 8 & 1.00 & 1.00 & base refit \\
\bottomrule
\end{tabular}
\end{table}

For OLMo causal analysis we first scan full natural transplants over the 11
layers supported by its public 616-prompt J-lens, then fix the independently
localized causal layer before sparse decomposition, and we additionally fit a
100-prompt lens to the exact adapted OLMo seed-3 weights. The CLUTRR
experiment trains eight Qwen adapters on relation chains of length two and
three; its outcome is reported in Section~\ref{sec:limitations}. The main
causal suite crosses three model scales, six independently
trained adapters per scale, report and independent-action consumers, and early
and late cue timing, and every linear candidate subspace is compared with the full
natural transplant, its orthogonal complement, and an equal-rank random control,
while sparse-cone fits use the reconstruction residual instead. Checkpoint-level
intervals in Figure~\ref{fig:checkpoint-transfer} come from 20,000 within-family
resamples of equally weighted checkpoints.

\subsection{Checkpoint-level inference}
\label{app:checkpoint-inference}

Episodes are nested in trained checkpoints, so pooled counts overstate the
number of independent observations. Table~\ref{tab:checkpoint-inference}
treats the checkpoint as the unit of inference. Per-checkpoint intervals are
Clopper--Pearson. Family-level intervals come from a two-level bootstrap
(20{,}000 draws) that resamples checkpoints and then episodes within each
resampled checkpoint, with within-checkpoint rates smoothed by the Jeffreys
prior so that an observed 0/$n$ keeps non-zero variance. Each rate is also
divided by the same checkpoint's full-state rate, which separates ``the
component does not transfer'' from ``nothing transfers at this site''. For
the equal-rank random control we test equivalence rather than report a
non-significant difference: the entity-J component is declared equivalent to
the control when the 90\% interval of the normalised difference lies inside
$\pm 5$ points, which is a two one-sided test at the 5\% level.

\begin{table}[ht]
\centering
\footnotesize
\setlength{\tabcolsep}{4pt}
\caption{Checkpoint-level results at the memory position. ``Full, by
checkpoint'' lists the full-state transfer count of each checkpoint.
``J / full'' is the entity-J rate normalised by the full-state rate, with its
95\% two-level bootstrap interval. ``J $-$ random'' is the normalised
difference from the equal-rank random control with its 90\% interval. The
jointly trained runs did not include a random control, so only the bound on
J / full is available there.}
\label{tab:checkpoint-inference}
\begin{tabular}{lllrll}
\toprule
Family & Consumer & Full, by checkpoint & J, pooled & J / full (95\%) & J $-$ random (90\%) \\
\midrule
Qwen-4B joint & action, early & 128, 62, 128, 128 of 128 & 0/512 & 0.000 [0, 0.014] & n/a \\
Qwen-4B joint & action, late & 128, 53, 128, 128 of 128 & 0/512 & 0.000 [0, 0.016] & n/a \\
Qwen-4B core & action & 32, 32, 32, 32 of 32 & 0/128 & 0.000 [0, 0.040] & 0.000 [$-$0.024, 0.024] \\
Qwen-4B core & report & 64, 64, 64, 64 of 64 & 0/256 & 0.000 [0, 0.020] & 0.000 [$-$0.012, 0.012] \\
OLMo-7B core & action & 32, 14, 26, 32 of 32 & 1/128 & 0.008 [0, 0.074] & 0.000 [$-$0.042, 0.042] \\
OLMo-7B core & report & 64, 61, 64, 64 of 64 & 0/256 & 0.000 [0, 0.020] & 0.000 [$-$0.012, 0.012] \\
OLMo-32B core & action & 32, 29, 17, 32 of 32 & 0/128 & 0.000 [0, 0.055] & 0.000 [$-$0.033, 0.034] \\
OLMo-32B core & report & 63, 59, 64, 51 of 64 & 0/256 & 0.000 [0, 0.022] & 0.000 [$-$0.013, 0.014] \\
\bottomrule
\end{tabular}
\end{table}

In all six cells that include the control, the entity-J component is
equivalent to an equal-rank random subspace within the 5-point margin, and
the task basis is not (normalised difference from the control between 0.86
and 1.01). Two limits apply. First, each family has four checkpoints, and
with zero or one transfer in every J and random cell the family-level
intervals are set largely by the smoothing prior and the episode count, not
by observed between-checkpoint variation. Second, the action cells have 32
episodes per checkpoint, so equivalence holds for the family but not for
each checkpoint alone: the largest single-checkpoint upper bound on the
J-minus-random difference is 0.10. The complement of the task basis on Qwen
reports is not equivalent to the control (0.039, 90\% interval 0.008 to
0.074), so that basis leaves a small part of the report effect outside it
(Section~\ref{sec:basis}). The partial learners are informative in the
same direction as the full learners: where full-state transfer is partial
(62/128, 53/128, 14/32, 17/32), the non-J complement or the task basis
tracks the full-state count and the entity-J component stays at zero.

The developmental study uses public OLMo-3-7B checkpoints and a fresh 32-prompt
WikiText Jacobian lens per selected pretraining checkpoint, and a public 616-prompt
lenses are used for Base and post-training checkpoints. Evaluation uses 512
held-out episodes per cell. The primary bottleneck consumer is trained on 4,096
disjoint states, and controls reduce this to 16 or 64 examples and 8 or 32 hidden
units. Task families, lens calibration windows, consumer initializations, and
evaluation seeds are disjoint in the replication.

For the 70B scale audit we load Qwen2.5-72B-Instruct in bfloat16 and fit a
96-prompt WikiText lens at layers 48, 64, 72, and 76 by exactly merging sixteen
disjoint prompt shards. At each layer a separately trained linear or nonlinear
action consumer receives the same frozen state and a new episode-randomized
codebook. No transformer weights are updated. The 4,096 non-evaluation states are
deterministically split into 2,048 class-mean-basis fitting states and 2,048
consumer-training states, both disjoint from the 512 intervention episodes. The
linear consumer computes eight entity logits $Wh+b$ and multiplies them by the
episode's $8\times8$ permutation matrix, and its tested action space is the effective
rank-eight row space of $W$. ``Four seeds'' here means four
consumer-training/evaluation seeds per frozen checkpoint, not four model
replications, and all intervention modes reuse the same 512 paired episodes.
Donor transfer means matching the intended donor identity, not the donor run's
prediction, and denominators retain episodes with an incorrect clean vocabulary
readout. We repeat the four-layer assay on Qwen2.5-72B Base with a separate
32-prompt lens, whose descriptive primary layer is 76 under the same
earliest-perfect-readout rule, and on Nemotron-70B with four consumer seeds per
task and disjoint basis-fitting, consumer-training, and 512-episode evaluation
sets.

\begin{figure}[ht]
    \centering
    \includegraphics[width=0.66\linewidth]{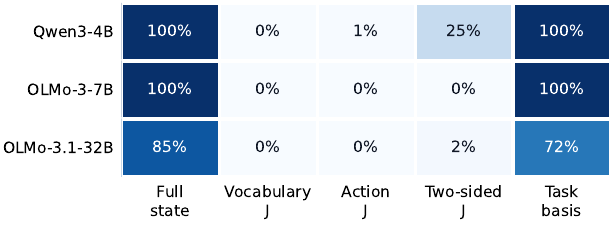}
    \caption{Output-derived tangent spaces do not identify the earlier reusable
    state. Counterfactual differences approach full-state action transfer across
    model scales, while vocabulary J-space and matched action Jacobians do not. The
    companion depth scan is Figure~\ref{fig:site-validity}.}
    \label{fig:output-spaces}
\end{figure}

\begin{figure}[ht]
    \centering
    \includegraphics[width=\linewidth]{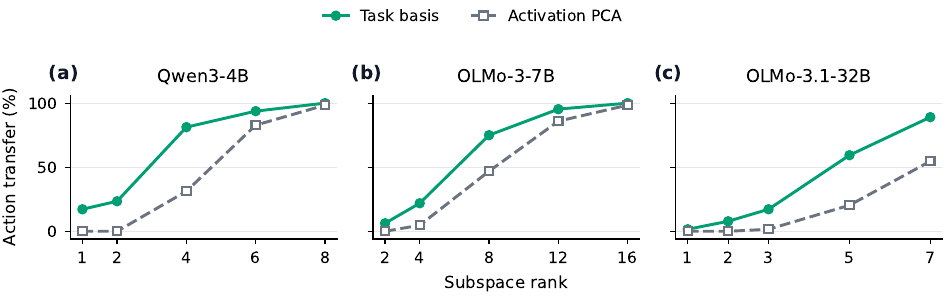}
    \caption{Counterfactual differences recover the shared causal factor more
    efficiently than activation PCA. Each point uses 64 held-out actions.}
    \label{fig:pca-rank}
\end{figure}

\begin{figure}[tb]
    \centering
    \includegraphics[width=\linewidth]{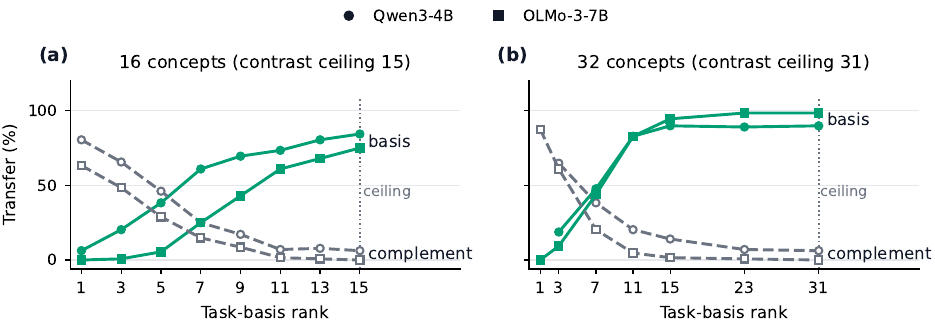}
    \caption{Task-basis transfer rises as complement transfer falls. The
    transition tracks the number of categorical contrasts, reaching rank 15
    for 16 concepts and rank 31 for 32 concepts.}
    \label{fig:capacity-rank}
\end{figure}

\begin{figure}[ht]
    \centering
    \includegraphics[width=0.66\linewidth]{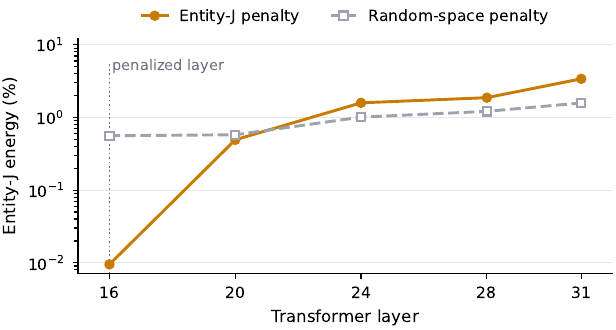}
    \caption{Optimization suppresses entity-J energy at the causal layer while
    alignment reappears near output. Behavior and non-J causal transfer remain
    intact.}
    \label{fig:bypass-appendix}
\end{figure}

Rank curves for the task basis and its activation-PCA baseline appear
in Figure~\ref{fig:pca-rank}, and capacity curves for the 16- and 32-concept
replications appear in Figure~\ref{fig:capacity-rank}, and the optimization
bypass depth profile in Figure~\ref{fig:bypass-appendix}.

\subsection{Preregistered confirmatory replication}
\label{app:confirmatory}

\paragraph{Protocol.} An exploratory pilot of 50 OLMo-3-7B models chose the
training recipe (100 head-warmup steps, 2{,}000 steps), the layer window, and
the inclusion gate. No recipe in the pilot trained reliably (two to six of
eight seeds passed), and no single layer was causal in every seed although
layers 12--18 together were. The pilot models are not part of the results
below. The preregistration, with the SHA-256 of every source file, was
written to storage by the training job before the first model was trained.
It fixes the seeds (600--615, 700--707, 800--807), one training run per seed
with no reruns or replacements, the gate, the three predictions of
Section~\ref{sec:confirmatory}, and the secondary analyses reported here.
Statistics follow Appendix~\ref{app:checkpoint-inference}. Each checkpoint is
evaluated on 256 held-out episodes per consumer, 128 per cue condition. The
three predictions also hold separately in each cue condition. We made no
deviations from the preregistration; the breakdown of amplified patches into
redirected, unchanged, and other outcomes was not preregistered and is
exploratory.

\paragraph{Checkpoints that fail the gate.} Six of 32 checkpoints fail and
are excluded from Table~\ref{tab:confirmatory}; Appendix~\ref{app:confirmatory-seeds}
lists every seed of both replications. Four are non-learners whose
action accuracy is at the four-way chance level (66/256): pair seeds 612 and
613 and four-consumer seeds 704 and 706. Two frozen-trunk seeds are partial
learners. Seed 800 reaches 220/256 on action as token and at least 251/256
elsewhere; its full-state patch transfers 228--256 episodes per consumer, the
J component 0--6, and the random control 0--7. Seed 804 reaches 166/256 and
169/256 on the two action consumers; full-state transfer is 148--164, the
non-J complement 146--165, and the J and random components agree to within
one episode for every consumer (25 and 24, 32 and 32, 0 and 0, 0 and 0). In
the non-learners every patch, including the full state, returns the same
chance-level counts. No excluded checkpoint shows J above the random control.

\begin{table}[ht]
\centering
\footnotesize
\setlength{\tabcolsep}{4pt}
\caption{Secondary analyses of the preregistered OLMo-3-7B replication, pooled over
passing checkpoints. Amplified patches scale the patched component by 16; the
three counts are episodes whose answer becomes the donor's, stays the
source's, or is neither. The last column is the vocabulary-site positive
control: verbal reports redirected by a J-coordinate swap at the final prompt
position of layer 28, at strengths 4 and 16.}
\label{tab:confirmatory-secondary}
\begin{tabular}{llrrl}
\toprule
Family & Consumer & J $\times 16$ (donor / source / other) & Random $\times 16$ donor & Readout swap \\
\midrule
Joint pair & report & 88 / 148 / 3348 & 9 & 1299, 1736 of 1792 \\
 & action head & 897 / 893 / 1794 & 2 & \\
Joint four & report & 63 / 49 / 1424 & 0 & 628, 752 of 768 \\
 & action as token & 61 / 52 / 1423 & 1 & \\
 & identity head & 178 / 236 / 1122 & 0 & \\
 & action head & 415 / 384 / 737 & 0 & \\
Frozen trunk & report & 22 / 15 / 1499 & 0 & 723, 768 of 768 \\
 & action as token & 0 / 0 / 1536 & 6 & \\
 & identity head & 192 / 207 / 1137 & 0 & \\
 & action head & 427 / 370 / 739 & 1 & \\
\bottomrule
\end{tabular}
\end{table}

\paragraph{Amplified patches and the positive control.}
Table~\ref{tab:confirmatory-secondary} gives the counts. At four times
natural size neither component moves any consumer by more than 2 points. At
16 times, the normalised J-minus-random difference for the action head is
0.25--0.28 (90\% intervals exclude zero in all three families), 0.12--0.13
for the identity head, and at most 0.04 for the vocabulary consumers. For
both heads the donor's answer is no more frequent than the source's and both
sit at the uniform rate over the head's outputs, so the amplified J patch
randomises the head's answer. The positive control qualifies in every family:
the 95\% lower bound of the redirect rate at strength 16 is 0.926, 0.930, and
0.991. In no passing checkpoint does the J component transfer more than one
episode in 256, and the largest per-checkpoint upper bound on J minus random
is 0.014. The entity-J share of the donor-minus-source difference at
the memory position is 0.0022--0.0025, against 0.0020--0.0022 for the random
subspace and 0.80--0.83 for the task bases, and it lies between 0.0019 and
0.0025 at every training snapshot (Table~\ref{tab:confirmatory-trajectory}).

\paragraph{Replication on OLMo-3.1-32B.} A second preregistration, written
after the OLMo-3-7B results were known, copies the claim, gate, margin, and
statistics unchanged and fixes seeds 1000--1015, 1100--1107, and 1200--1207.
An exploratory pilot of eight 32B models (not part of the results) scanned
layer windows. Where the state is read varied by seed and consumer: in some
models a patch of layers 16--20 suffices and in others it does nothing, and
in some the report is redirected by layers 28--32 while the action is not.
The confirmatory window was therefore fixed by rule as the smallest
contiguous range containing every scanned window that transferred at least
90\% for some consumer of some passing pilot model, which is layers 16--32.
That exact window was not run in the pilot. The lens is the one fitted on the
unadapted base model in the pilot job, identified by its SHA-256 in the
preregistration. No training snapshots were collected. We made no
deviations; the analyses of outcome breakdowns and of excluded checkpoints
below are exploratory.

Five of 16 pair seeds (1001, 1004, 1010, 1013, 1014) are non-learners with
action accuracy at chance (62--66 of 256) and are excluded; all quad and
frozen seeds pass. Two passing checkpoints transfer only partly under the
full-state patch: four-consumer seed 1103 (131 and 129 of 256 on the two
action consumers, 228 on report) and frozen seed 1202 (206 and 171 on the
action consumers). Both stay in the analysis as preregistered; in both, the J
and random components transfer 0 of 256 for every consumer and the non-J
complement matches the full state to within two episodes. Across the 27
passing checkpoints the largest J count is 4 of 256 (action as token, seed
1100), where the random control also moves 4. Taken per cue condition, the three predictions hold in every
cell except the late-cue action consumers of the four-consumer family. There
the full-state patch of seed 1103 transfers only 3 and 1 of 128 late-cue
actions (128 of 128 early-cue), so rates normalised by it are undefined and
the intervals fail; J and random are both 0 of 128 in that checkpoint, and
in the other seven checkpoints the late-cue full state transfers 896 and 891
of 896 with J and random at 0 and 1. The largest per-checkpoint upper bound on J minus random is
0.021. The vocabulary-site control redirects 1{,}393/1{,}408,
1{,}009/1{,}024, and 1{,}024/1{,}024 reports at layer 57 and qualifies in
every family, with 95\% lower
bounds of 0.968, 0.949, and 0.992 at strength 16. The normalised
J-minus-random difference at 16 times scale is 0.24--0.26 for the action
head and 0.09--0.12 for the identity head, with 90\% intervals that exclude
zero, and within $\pm 0.03$ for the vocabulary consumers.

At 16 times natural size the J patch again randomises the heads: the action
head returns the donor's action, the source's action, and one of the other
two in 689, 710, and 1{,}417 of 2{,}816 pair episodes (486, 482, 1{,}080 and
501, 506, 1{,}041 of 2{,}048 in the other families), against at most 4 for
the amplified random patch. Unlike on OLMo-3-7B, a four-fold J patch already
changes 36--53\% of action-head answers, and 34\% of the changed answers are
the donor's in every family, which is the rate expected if the changed answer
is drawn uniformly from the three other actions.

The excluded non-learners show one effect that the passing checkpoints do
not. These models learned only the verbal report, and their full-state patch
redirects 48, 109, 120, 198, and 214 of 256 reports. The J component alone
redirects none, but removing it from the patch lowers the count to 41, 44,
82, 197, and 196, while removing the random subspace leaves it unchanged (48,
110, 120, 198, 213). In report-only checkpoints of this model, part of the
state that the report reads therefore lies in J: J is not sufficient, but it
is not dispensable either. In the passing pair checkpoints the same gap is
25 of 2{,}790 reports and zero for the action head.

\paragraph{Through training.} Table~\ref{tab:confirmatory-trajectory} follows
the 14 passing pair models. Before the task is learned, the answer after any
patch coincides with the donor's about as often as an unpatched guess does,
so the early J counts are a guessing baseline and equal the full-state
counts. As accuracy rises, full-state transfer rises with it and the J count
falls to zero. The entity-J share of the stored difference moves from 0.0019
to 0.0025 over training, against 0.0020 for the random subspace; the two
non-learners stay between 0.0019 and 0.0023.

\begin{table}[ht]
\centering
\footnotesize
\setlength{\tabcolsep}{5pt}
\caption{Training trajectory of the 14 passing pair models, 64 episodes per
checkpoint and snapshot (896 per cell). ``J energy'' is the mean share of the
donor-minus-source difference inside the entity-J subspace over layers
12--18; the equal-rank random share is 0.0020 at every snapshot.}
\label{tab:confirmatory-trajectory}
\begin{tabular}{rrrrrrrr}
\toprule
 & \multicolumn{2}{c}{Unpatched accuracy} & \multicolumn{2}{c}{Full-state transfer} & \multicolumn{2}{c}{Entity-J transfer} & \\
\cmidrule(lr){2-3}\cmidrule(lr){4-5}\cmidrule(lr){6-7}
Step & action & report & action & report & action & report & J energy \\
\midrule
100 & 231 & 56 & 231 & 112 & 233 & 112 & 0.0019 \\
250 & 238 & 336 & 267 & 207 & 236 & 83 & 0.0019 \\
500 & 412 & 518 & 411 & 435 & 162 & 60 & 0.0020 \\
750 & 648 & 777 & 645 & 733 & 75 & 20 & 0.0024 \\
1000 & 771 & 885 & 787 & 847 & 51 & 1 & 0.0024 \\
1500 & 868 & 895 & 866 & 858 & 9 & 0 & 0.0025 \\
2000 (final, of 3584) & 3584 & 3579 & 3584 & 3548 & 0 & 0 & 0.0025 \\
\bottomrule
\end{tabular}
\end{table}

\subsection{Preregistered multi-step extension: \textsc{LateBind-Chain}}
\label{app:chain}

\paragraph{Task.} An entity is stored at marker 0. Each of $L$ steps then
shows a swap table (a derangement of the eight entities) and a codes table
(entity to one of four single-token codewords). The model must store the
swapped entity at that step's \texttt{[MEM]} marker and answer with its
codeword; after the last step it names the entity it holds. After each
marker, the attention mask hides everything from the start of the evidence up
to that marker, and every answer token is hidden from all later positions.
The state at the marker is therefore the only route from one step to the
next, and teacher-forced and free-running rollouts coincide. Consumers are
the codeword token and a linear identity head at each step, and the final
report. The donor episode has the same tables and starts from a different
entity, so source and donor hold different entities at every marker.

\paragraph{Protocol.} The protocol was fixed and hashed before any
confirmatory model was trained (preregistration SHA-256
\texttt{585728\ldots 487c1f}). OLMo-3-7B, LoRA rank 16, the
base-model lens of Appendix~\ref{app:confirmatory}; training episodes have
length uniform on $1..L$, with an auxiliary loss in which the identity head
reads the held entity at every marker. One marker's span is patched from the
donor over layers 10--30 together. An episode counts as a transfer only if
\emph{every} answer of that consumer after the patched marker equals the
donor's. Counts are pooled over the patched markers within a checkpoint (five
markers, 256 episodes each). The gate is 95\% unpatched accuracy on every
codeword step, every identity-head step, and the report. P1--P3 are as in
Appendix~\ref{app:confirmatory}, with P3 restricted to sufficiency of a
rank-8 task basis fitted at the patched marker. Five exploratory pilots (40
models, seeds 2000--2407) chose the codewords, the layer window, and the
auxiliary loss. The first pilots used a two-token codeword, which gave source
and donor different token layouts and made even an all-layer patch decay over
steps; narrower windows (12--18, 18--30) failed at some markers; and without
the auxiliary loss no eight-step model passed in 12{,}000 steps and three of
four four-step models were still at chance after 6{,}000.

\paragraph{Result, $L=4$ (seeds 2500--2507, 12{,}000 steps).} One checkpoint
passes the gate; the other seven are partial learners that are at or near
100\% on the first two or three steps (Table~\ref{tab:chain}). In the passing
checkpoint all three predictions hold for all three consumers. The normalised
J-minus-random difference is 0 (90\% interval within $\pm 0.007$); the non-J
complement reproduces the full-state effect (ratio 1.000, 95\% lower bound
0.977); the task basis reaches 0.988--0.992 of it (lower bound 0.966). With
one checkpoint these intervals reflect episode sampling only. For the
identity head and the report the counts are 1{,}180 and 1{,}185 (full), 0 and
10 (J), 0 and 10 (random), 1{,}180 and 1{,}185 (non-J). Transfer does not
weaken with distance. Patching marker 0 changes the first, second and third
answers to the donor's in 256 of 256 episodes each and the fourth, after
four rewrites of the state, in 236; the same 236 holds whichever marker is
patched. All non-transfers therefore fall on the fourth step, which this
checkpoint has learned least well (245/256 unpatched). The J and random
patches change no identity-head answer at any distance, and 6 codeword
answers each.

The partial learners are not part of the confirmatory analysis. Their full
state transfers less often because a rollout that passes through an unlearned
step cannot match the donor, but within each checkpoint J equals random to
within three episodes and the non-J complement equals the full state to
within five. Their nonzero J and random counts come from the last marker,
after which only one codeword and the report remain: where that step is
unlearned, the model's guess coincides with the donor's by chance whatever is
patched (in seed 2505 all spaces, including the full state, score 58 there).

\begin{table}[tb]
    \caption{\textsc{LateBind-Chain}, $L=4$, OLMo-3-7B, layers 10--30.
    Episodes (of 1{,}280: five patched markers $\times$ 256) in which every
    later codeword answer becomes the donor's. ``Last step'' and ``episode''
    are unpatched accuracy on the fourth codeword and on all nine answers, of
    256. Only seed 2504 passes the preregistered gate.}
    \label{tab:chain}
    \centering
    \footnotesize
    \setlength{\tabcolsep}{5pt}
    \begin{tabular}{llrrrrrrr}
        \toprule
        Seed & Gate & Last step & Episode & Full & Entity J & Random & Non-J & Task basis \\
        \midrule
        2504 & pass & 245 & 241 & 1180 & 6 & 6 & 1180 & 1170 \\
        \midrule
        2500 & partial & 100 & 45 & 467 & 58 & 57 & 467 & 444 \\
        2501 & partial & 110 & 66 & 386 & 60 & 62 & 387 & 358 \\
        2502 & partial & 221 & 211 & 1025 & 11 & 11 & 1025 & 999 \\
        2503 & partial & 138 & 80 & 546 & 35 & 38 & 551 & 543 \\
        2505 & partial & 65 & 8 & 286 & 58 & 58 & 286 & 281 \\
        2506 & partial & 159 & 120 & 693 & 42 & 43 & 692 & 682 \\
        2507 & partial & 206 & 206 & 1050 & 12 & 11 & 1050 & 968 \\
        \bottomrule
    \end{tabular}
\end{table}

\paragraph{Result, $L=8$ (seeds 2600--2607, 20{,}000 steps).} No checkpoint
passes the gate. All eight learn the first three steps (at least 248/256),
three also learn the fourth (one of them reaches 243/256 on the fifth), and none exceeds 103/256 on the sixth codeword, so
the preregistered analysis has no checkpoints and we draw no conclusion at
this length. A whole-rollout criterion is uninformative for these models,
since no unpatched eight-step episode is fully correct.

\paragraph{Secondary analyses (passing checkpoint).} The complement of the
task basis is not empty: it transfers 165, 150 and 180 of 1{,}280 rollouts
for the three consumers (normalised 0.13--0.15), mostly at the middle
markers, so rank 8 is sufficient but not exhaustive here. The basis fitted at
marker 0 transfers 0.46--0.57 of the full effect when applied at all markers
(232/256 at marker 0, 33--154 at later markers), so the code is not held in
one fixed subspace across steps. As in the single-step replications, an
amplified J patch is not inert: at 4 times scale it moves 80 codeword
rollouts to the donor's answer against 6 for the random control (normalised
difference 0.063, 90\% interval 0.050--0.076), and at 16 times scale it moves
29 identity-head rollouts against 1. A full-state patch reproduces the donor
run's own later predictions in 255 or 256 of 256 episodes at every marker.
The late-layer readout control changes 2 of 256 reports for every space.

\subsection{Every seed of the preregistered replications}
\label{app:confirmatory-seeds}

Tables~\ref{tab:seeds-7} and~\ref{tab:seeds-32} list all 64 seeds of the
replications of Appendix~\ref{app:confirmatory}, including the eleven that
fail the gate, with the per-checkpoint counts that
Tables~\ref{tab:confirmatory} and~\ref{tab:confirmatory-32} pool. Over all
seeds and consumers, passing or not, the entity-J count exceeds the
random-control count in one cell, by one episode (seed 804, action head); it
is one or two episodes below it in five cells, all in seeds that fail the
gate, and equal to it everywhere else.

\begin{table}[H]
\centering
\scriptsize
\setlength{\tabcolsep}{2.6pt}
\caption{Every seed of the preregistered OLMo-3-7B replication (26 of 32 pass the gate). For each consumer: unpatched accuracy (Acc.), then counterfactual transfers under the full-state (F), entity-J (J), equal-rank random (R), and non-J (N) patches, each out of 256 episodes pooled over both cue conditions. Joint-pair models have two consumers. The passing rows sum to Table~\ref{tab:confirmatory}.}
\label{tab:seeds-7}
\begin{tabular}{llrrrrrrrrrrrrrrrrrrrrr}
\toprule
Family & Seed & Gate & \multicolumn{5}{c}{Report} & \multicolumn{5}{c}{Action as token} & \multicolumn{5}{c}{Identity head} & \multicolumn{5}{c}{Action head} \\
\cmidrule(lr){4-8}\cmidrule(lr){9-13}\cmidrule(lr){14-18}\cmidrule(lr){19-23}
 &  &  & Acc. & F & J & R & N & Acc. & F & J & R & N & Acc. & F & J & R & N & Acc. & F & J & R & N \\
\midrule
Joint pair & 600 & pass & 256 & 256 & 0 & 0 & 256 & -- & -- & -- & -- & -- & -- & -- & -- & -- & -- & 256 & 256 & 0 & 0 & 256 \\
 & 601 & pass & 256 & 252 & 0 & 0 & 252 & -- & -- & -- & -- & -- & -- & -- & -- & -- & -- & 256 & 256 & 0 & 0 & 256 \\
 & 602 & pass & 256 & 256 & 0 & 0 & 256 & -- & -- & -- & -- & -- & -- & -- & -- & -- & -- & 256 & 256 & 0 & 0 & 256 \\
 & 603 & pass & 256 & 256 & 0 & 0 & 256 & -- & -- & -- & -- & -- & -- & -- & -- & -- & -- & 256 & 256 & 0 & 0 & 256 \\
 & 604 & pass & 256 & 256 & 0 & 0 & 256 & -- & -- & -- & -- & -- & -- & -- & -- & -- & -- & 256 & 256 & 0 & 0 & 256 \\
 & 605 & pass & 256 & 256 & 0 & 0 & 256 & -- & -- & -- & -- & -- & -- & -- & -- & -- & -- & 256 & 256 & 0 & 0 & 256 \\
 & 606 & pass & 256 & 250 & 0 & 0 & 250 & -- & -- & -- & -- & -- & -- & -- & -- & -- & -- & 256 & 256 & 0 & 0 & 256 \\
 & 607 & pass & 256 & 256 & 0 & 0 & 256 & -- & -- & -- & -- & -- & -- & -- & -- & -- & -- & 256 & 256 & 0 & 0 & 256 \\
 & 608 & pass & 256 & 256 & 0 & 0 & 256 & -- & -- & -- & -- & -- & -- & -- & -- & -- & -- & 256 & 256 & 0 & 0 & 256 \\
 & 609 & pass & 256 & 256 & 0 & 0 & 256 & -- & -- & -- & -- & -- & -- & -- & -- & -- & -- & 256 & 256 & 0 & 0 & 256 \\
 & 610 & pass & 251 & 242 & 0 & 0 & 241 & -- & -- & -- & -- & -- & -- & -- & -- & -- & -- & 256 & 256 & 0 & 0 & 256 \\
 & 611 & pass & 256 & 255 & 0 & 0 & 255 & -- & -- & -- & -- & -- & -- & -- & -- & -- & -- & 256 & 256 & 0 & 0 & 256 \\
 & 612 & non-learner & 256 & 256 & 0 & 0 & 256 & -- & -- & -- & -- & -- & -- & -- & -- & -- & -- & 66 & 57 & 52 & 52 & 55 \\
 & 613 & non-learner & 256 & 0 & 0 & 0 & 0 & -- & -- & -- & -- & -- & -- & -- & -- & -- & -- & 66 & 73 & 73 & 73 & 73 \\
 & 614 & pass & 256 & 245 & 0 & 0 & 245 & -- & -- & -- & -- & -- & -- & -- & -- & -- & -- & 256 & 256 & 0 & 0 & 256 \\
 & 615 & pass & 256 & 256 & 0 & 0 & 256 & -- & -- & -- & -- & -- & -- & -- & -- & -- & -- & 256 & 256 & 0 & 0 & 256 \\
\midrule
Joint four & 700 & pass & 256 & 244 & 0 & 0 & 242 & 256 & 256 & 0 & 0 & 256 & 256 & 228 & 0 & 0 & 227 & 256 & 256 & 0 & 0 & 256 \\
 & 701 & pass & 256 & 253 & 0 & 0 & 253 & 256 & 256 & 0 & 0 & 256 & 256 & 254 & 0 & 0 & 254 & 256 & 256 & 0 & 0 & 256 \\
 & 702 & pass & 256 & 256 & 0 & 0 & 256 & 256 & 256 & 0 & 0 & 256 & 256 & 256 & 0 & 0 & 256 & 256 & 256 & 0 & 0 & 256 \\
 & 703 & pass & 256 & 256 & 0 & 0 & 256 & 251 & 252 & 1 & 1 & 252 & 256 & 252 & 0 & 0 & 252 & 256 & 256 & 0 & 0 & 256 \\
 & 704 & non-learner & 26 & 23 & 23 & 23 & 23 & 73 & 57 & 61 & 62 & 60 & 28 & 31 & 31 & 31 & 31 & 66 & 73 & 73 & 73 & 73 \\
 & 705 & pass & 256 & 255 & 0 & 0 & 255 & 256 & 256 & 0 & 0 & 256 & 256 & 242 & 0 & 0 & 242 & 256 & 256 & 0 & 0 & 256 \\
 & 706 & non-learner & 149 & 103 & 12 & 13 & 99 & 72 & 74 & 73 & 75 & 74 & 34 & 31 & 31 & 31 & 31 & 66 & 64 & 64 & 64 & 64 \\
 & 707 & pass & 256 & 256 & 0 & 0 & 256 & 256 & 256 & 0 & 0 & 256 & 256 & 256 & 0 & 0 & 256 & 256 & 256 & 0 & 0 & 256 \\
\midrule
Frozen trunk & 800 & partial & 256 & 256 & 0 & 0 & 256 & 220 & 228 & 6 & 7 & 228 & 256 & 256 & 0 & 0 & 256 & 251 & 249 & 0 & 0 & 249 \\
 & 801 & pass & 256 & 256 & 0 & 0 & 256 & 249 & 245 & 1 & 1 & 245 & 256 & 256 & 0 & 0 & 256 & 256 & 254 & 0 & 0 & 254 \\
 & 802 & pass & 252 & 254 & 0 & 0 & 254 & 247 & 239 & 0 & 0 & 239 & 256 & 256 & 0 & 0 & 256 & 255 & 256 & 0 & 0 & 256 \\
 & 803 & pass & 256 & 256 & 0 & 0 & 256 & 256 & 256 & 0 & 0 & 256 & 256 & 256 & 0 & 0 & 256 & 256 & 256 & 0 & 0 & 256 \\
 & 804 & partial & 256 & 151 & 0 & 0 & 151 & 166 & 164 & 32 & 32 & 165 & 256 & 148 & 0 & 0 & 146 & 169 & 154 & 25 & 24 & 154 \\
 & 805 & pass & 256 & 256 & 0 & 0 & 256 & 256 & 256 & 0 & 0 & 256 & 256 & 256 & 0 & 0 & 256 & 256 & 256 & 0 & 0 & 256 \\
 & 806 & pass & 256 & 256 & 0 & 0 & 256 & 256 & 256 & 0 & 0 & 256 & 256 & 256 & 0 & 0 & 256 & 256 & 256 & 0 & 0 & 256 \\
 & 807 & pass & 256 & 256 & 0 & 0 & 256 & 254 & 254 & 1 & 1 & 254 & 256 & 256 & 0 & 0 & 256 & 255 & 255 & 0 & 0 & 255 \\
\bottomrule
\end{tabular}
\end{table}

\begin{table}[H]
\centering
\scriptsize
\setlength{\tabcolsep}{2.6pt}
\caption{Every seed of the preregistered OLMo-3.1-32B replication (27 of 32 pass the gate). For each consumer: unpatched accuracy (Acc.), then counterfactual transfers under the full-state (F), entity-J (J), equal-rank random (R), and non-J (N) patches, each out of 256 episodes pooled over both cue conditions. Joint-pair models have two consumers. The passing rows sum to Table~\ref{tab:confirmatory-32}.}
\label{tab:seeds-32}
\begin{tabular}{llrrrrrrrrrrrrrrrrrrrrr}
\toprule
Family & Seed & Gate & \multicolumn{5}{c}{Report} & \multicolumn{5}{c}{Action as token} & \multicolumn{5}{c}{Identity head} & \multicolumn{5}{c}{Action head} \\
\cmidrule(lr){4-8}\cmidrule(lr){9-13}\cmidrule(lr){14-18}\cmidrule(lr){19-23}
 &  &  & Acc. & F & J & R & N & Acc. & F & J & R & N & Acc. & F & J & R & N & Acc. & F & J & R & N \\
\midrule
Joint pair & 1000 & pass & 256 & 256 & 0 & 0 & 256 & -- & -- & -- & -- & -- & -- & -- & -- & -- & -- & 256 & 256 & 0 & 0 & 256 \\
 & 1001 & non-learner & 256 & 48 & 0 & 0 & 41 & -- & -- & -- & -- & -- & -- & -- & -- & -- & -- & 65 & 76 & 75 & 76 & 76 \\
 & 1002 & pass & 256 & 256 & 0 & 0 & 256 & -- & -- & -- & -- & -- & -- & -- & -- & -- & -- & 256 & 256 & 0 & 0 & 256 \\
 & 1003 & pass & 256 & 256 & 0 & 0 & 256 & -- & -- & -- & -- & -- & -- & -- & -- & -- & -- & 256 & 256 & 0 & 0 & 256 \\
 & 1004 & non-learner & 256 & 109 & 0 & 0 & 44 & -- & -- & -- & -- & -- & -- & -- & -- & -- & -- & 66 & 64 & 64 & 64 & 64 \\
 & 1005 & pass & 256 & 256 & 0 & 0 & 256 & -- & -- & -- & -- & -- & -- & -- & -- & -- & -- & 256 & 256 & 0 & 0 & 256 \\
 & 1006 & pass & 256 & 256 & 0 & 0 & 256 & -- & -- & -- & -- & -- & -- & -- & -- & -- & -- & 256 & 256 & 0 & 0 & 256 \\
 & 1007 & pass & 256 & 242 & 0 & 0 & 228 & -- & -- & -- & -- & -- & -- & -- & -- & -- & -- & 256 & 256 & 0 & 0 & 256 \\
 & 1008 & pass & 256 & 244 & 0 & 0 & 233 & -- & -- & -- & -- & -- & -- & -- & -- & -- & -- & 256 & 256 & 0 & 0 & 256 \\
 & 1009 & pass & 256 & 256 & 0 & 0 & 256 & -- & -- & -- & -- & -- & -- & -- & -- & -- & -- & 256 & 256 & 0 & 0 & 256 \\
 & 1010 & non-learner & 256 & 120 & 0 & 0 & 82 & -- & -- & -- & -- & -- & -- & -- & -- & -- & -- & 62 & 68 & 68 & 68 & 68 \\
 & 1011 & pass & 256 & 256 & 0 & 0 & 256 & -- & -- & -- & -- & -- & -- & -- & -- & -- & -- & 256 & 256 & 0 & 0 & 256 \\
 & 1012 & pass & 256 & 256 & 0 & 0 & 256 & -- & -- & -- & -- & -- & -- & -- & -- & -- & -- & 256 & 256 & 0 & 0 & 256 \\
 & 1013 & non-learner & 256 & 198 & 0 & 0 & 197 & -- & -- & -- & -- & -- & -- & -- & -- & -- & -- & 65 & 68 & 73 & 73 & 69 \\
 & 1014 & non-learner & 256 & 214 & 0 & 0 & 196 & -- & -- & -- & -- & -- & -- & -- & -- & -- & -- & 66 & 64 & 64 & 64 & 64 \\
 & 1015 & pass & 256 & 256 & 0 & 0 & 256 & -- & -- & -- & -- & -- & -- & -- & -- & -- & -- & 256 & 256 & 0 & 0 & 256 \\
\midrule
Joint four & 1100 & pass & 256 & 256 & 0 & 0 & 256 & 249 & 251 & 4 & 4 & 250 & 256 & 256 & 0 & 0 & 256 & 256 & 256 & 0 & 0 & 256 \\
 & 1101 & pass & 256 & 256 & 0 & 0 & 256 & 256 & 256 & 0 & 0 & 256 & 256 & 256 & 0 & 0 & 256 & 256 & 256 & 0 & 0 & 256 \\
 & 1102 & pass & 256 & 256 & 0 & 0 & 256 & 256 & 256 & 0 & 0 & 256 & 256 & 256 & 0 & 0 & 256 & 256 & 256 & 0 & 0 & 256 \\
 & 1103 & pass & 256 & 228 & 0 & 0 & 226 & 256 & 129 & 0 & 0 & 129 & 256 & 242 & 0 & 0 & 241 & 256 & 131 & 0 & 0 & 131 \\
 & 1104 & pass & 256 & 256 & 0 & 0 & 256 & 256 & 256 & 0 & 0 & 256 & 256 & 256 & 0 & 0 & 256 & 256 & 256 & 0 & 0 & 256 \\
 & 1105 & pass & 256 & 256 & 0 & 0 & 256 & 256 & 256 & 0 & 0 & 256 & 256 & 256 & 0 & 0 & 256 & 256 & 256 & 0 & 0 & 256 \\
 & 1106 & pass & 256 & 256 & 0 & 0 & 256 & 256 & 256 & 0 & 0 & 256 & 256 & 256 & 0 & 0 & 256 & 256 & 256 & 0 & 0 & 256 \\
 & 1107 & pass & 256 & 256 & 0 & 0 & 256 & 256 & 256 & 0 & 0 & 256 & 256 & 256 & 0 & 0 & 256 & 256 & 256 & 0 & 0 & 256 \\
\midrule
Frozen trunk & 1200 & pass & 256 & 256 & 0 & 0 & 256 & 256 & 256 & 0 & 0 & 256 & 256 & 256 & 0 & 0 & 256 & 256 & 256 & 0 & 0 & 256 \\
 & 1201 & pass & 256 & 256 & 0 & 0 & 256 & 256 & 256 & 0 & 0 & 256 & 256 & 256 & 0 & 0 & 256 & 256 & 256 & 0 & 0 & 256 \\
 & 1202 & pass & 256 & 256 & 0 & 0 & 255 & 256 & 171 & 0 & 0 & 171 & 256 & 242 & 0 & 0 & 242 & 256 & 206 & 0 & 0 & 204 \\
 & 1203 & pass & 256 & 256 & 0 & 0 & 256 & 256 & 256 & 0 & 0 & 256 & 256 & 256 & 0 & 0 & 256 & 256 & 256 & 0 & 0 & 256 \\
 & 1204 & pass & 256 & 256 & 0 & 0 & 256 & 256 & 256 & 0 & 0 & 256 & 256 & 256 & 0 & 0 & 256 & 256 & 256 & 0 & 0 & 256 \\
 & 1205 & pass & 256 & 256 & 0 & 0 & 256 & 256 & 256 & 0 & 0 & 256 & 256 & 256 & 0 & 0 & 256 & 256 & 256 & 0 & 0 & 256 \\
 & 1206 & pass & 256 & 256 & 0 & 0 & 256 & 256 & 256 & 0 & 0 & 256 & 256 & 256 & 0 & 0 & 256 & 254 & 256 & 0 & 0 & 256 \\
 & 1207 & pass & 256 & 256 & 0 & 0 & 256 & 256 & 256 & 0 & 0 & 256 & 256 & 256 & 0 & 0 & 256 & 256 & 256 & 0 & 0 & 256 \\
\bottomrule
\end{tabular}
\end{table}

\FloatBarrier
\subsection{Frozen-checkpoint availability details}
\label{app:frozen}

Every result in this subsection and in Section~\ref{sec:availability} attaches a
consumer to a frozen transformer and therefore establishes availability rather
than mediation during training. None of the mediation claims in
Section~\ref{sec:mediation} depend on it.

\begin{figure}[tb]
    \centering
    \includegraphics[width=\linewidth]{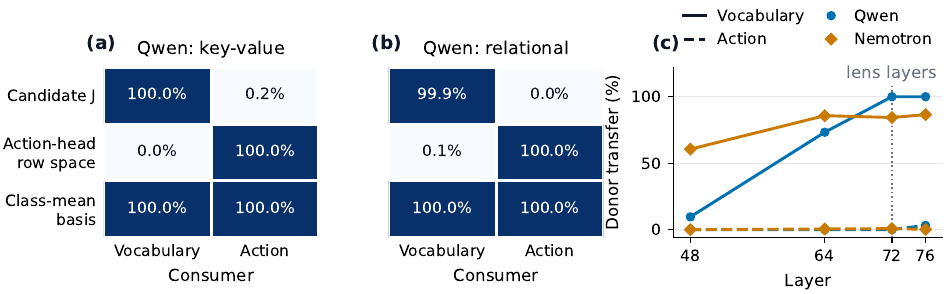}
    \caption{The full 70B availability experiment. In Qwen, swapping the
    candidate J subspace redirects the vocabulary consumer but not the action
    consumer. Swapping the action head's row space gives the reverse pattern.
    A class-mean basis redirects both. The depth panel shows the separation
    across all tested layers in Qwen and Nemotron.}
    \label{fig:qwen72-main}
\end{figure}

Figure~\ref{fig:qwen72-main} reports these runs. Its Qwen cells show donor
transfer over four consumer-training and evaluation seeds on one frozen
checkpoint, with 512 episodes per seed and task. Its depth panel uses default
seed 20260730, averages the two tasks, and shows every tested layer for both
models, with the vocabulary consumer solid and the action consumer dashed.

The action-space intervention in Figure~\ref{fig:qwen72-main} is a positive
control that holds by construction for a linear head; the class-mean basis is
the more important control because it uses no output gradients. The
highlighted layer is the earliest with perfect clean readout on the audit
episodes, not a held-out localization result. These caveats keep the 70B
evidence at the availability level and do not touch the mediation result.

\begin{figure}[ht]
    \centering
    \includegraphics[width=\linewidth]{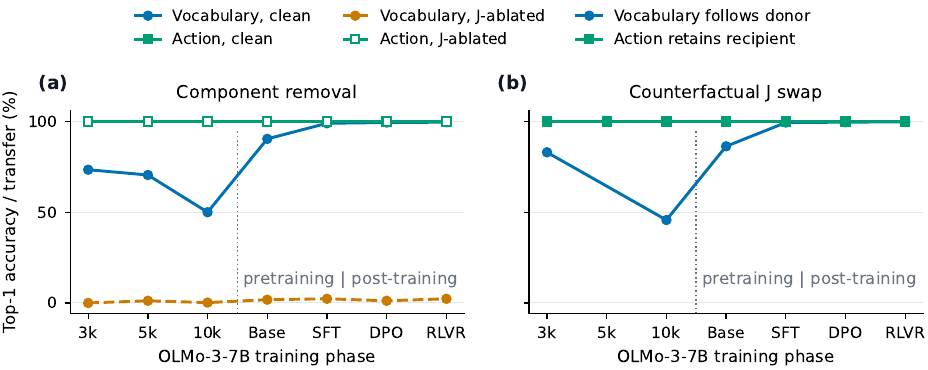}
    \caption{Developmental dissociation in OLMo-3-7B. Both
    consumers receive the same state and the action mapping is revealed only
    afterward. Removing J-coordinates destroys vocabulary readout but preserves
    action (left), while counterfactual J-swaps redirect vocabulary toward the donor
    while action retains the recipient (right). The dotted line separates
    pretraining checkpoints from Base and post-training.}
    \label{fig:developmental-bottleneck}
\end{figure}

\begin{figure}[ht]
    \centering
    \includegraphics[width=\linewidth]{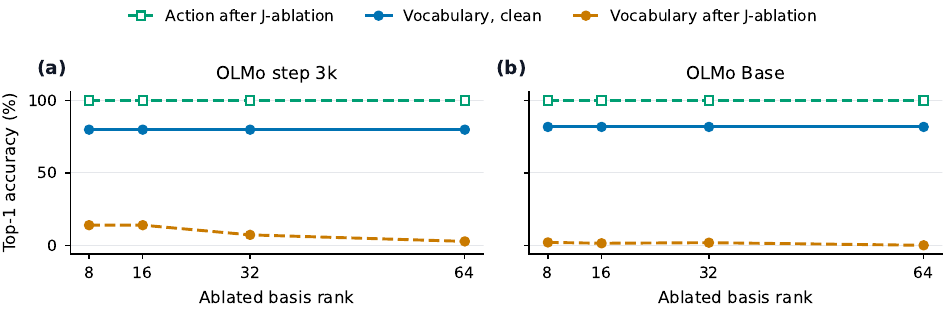}
    \caption{The exact-state action path survives increasingly broad
    output/J-manifold ablation. All action curves remain at 1.0 through rank
    64, and vocabulary readout remains strongly disrupted.}
    \label{fig:bottleneck-rank-appendix}
\end{figure}

At step 3k the swap rates corresponding to Base layer 30 are .830
vocabulary-donor and .998 action-recipient. Weak-consumer controls at 3k give
.895 clean and .881 ablated action accuracy, so the low-data consumers show
small J-dependent losses under the most restrictive setting, and candidate J-space
contains some shared information without being the dominant path. Fixed
final-checkpoint lenses and disjoint 32-prompt per-checkpoint lenses give the
same readout trajectory from 1k through 1.4M pretraining steps, so its shape
is not a lens-fitting artifact. The
dissociation across those checkpoints appears in
Figure~\ref{fig:developmental-bottleneck}.
Qwen2.5-72B rank sweeps and stress fits appear with
Figure~\ref{fig:bottleneck-rank-appendix}.

\begin{table}[ht]
    \caption{Attempts to rescue J-mediation at the memory position. Counts are
    counterfactual transfers on matched episodes. Positive controls: effector row space 256/256,
    final-position J-swap 128/128 at $16\times$ strength, output lens 59/64 and 64/64.}
    \label{tab:controls}
    \centering
    \scriptsize
    \setlength{\tabcolsep}{5pt}
    \begin{tabular}{lll}
        \toprule
        Control & J component & Full state / complement \\
        \midrule
        Two-layer MLP effector & 1/1,024 & 978/1,024 \\
        MLP's own output Jacobian & 23/1,024 & 952/1,024 (complement) \\
        MLP output Jacobian by family (4B/7B/32B) & 9, 14, 1 & 512, 466, 322 \\
        Prompt-local, two-sided tangents (4B) & 43/256, 70/256 & 256/256 \\
        Exact-checkpoint, mask-matched lens refit & 0/1,024 & 1,024/1,024 \\
        Sparse cone $k{=}100$, 500 refine steps & 0/64 & 64/64 \\
        Component amplified to $16\times$ & $\leq$5/128 & 125/128 \\
        Patched across all supported layers & 0/768 & 754/768 \\
        Two-move policy head (\,+\,observation) & 2/640 (1/640) & 633/640 (627/640) \\
        \bottomrule
    \end{tabular}
\end{table}

\subsection{Extended independent-effector controls}
\label{app:effector}

\effectorcontroldetails

\subsection{Additional robustness and capacity results}
\label{app:robustness}

For Qwen2.5-72B, the 96-prompt rank sweep on default seed 20260730 (ranks 8,
16, 32, 64) gives 99.9--100\% vocabulary-donor transfer and 0--0.2\%
action-donor transfer across both task families, key--value and relational
episodes. In a separate 32-prompt stress
fit, we deliberately expand the basis with unrelated vocabulary directions.
At ranks 128, 256, 512, and 1,024, action-donor transfer is respectively
0.6, 1.4, 4.5, and 13.9\% for key--value episodes and 0.2, 0.2, 0.2, and
3.7\% for relational episodes. Action accuracy after removing these spaces
remains 100\% throughout. Thus sufficiently broad output-aligned spans begin
to overlap the action path, as expected in a finite residual stream, without
making the sparse verbal component necessary for action.

\additionalresultdetails

\subsection{Optimization and sparse-coordinate controls}
\label{app:optimization}

\optimizationdetails

\subsection{Mask-matched lenses and structured-head protocol}

These robustness tests were selected adaptively after the ordinary-mask null
and reviewer feedback. They are not preregistered confirmatory tests. For each
fit, the J-lens estimator is unchanged except that every forward pass uses the
same Boolean LateBind bottleneck mask as training and intervention. Prompts,
checkpoint, chat template, and full (166--201 token) sequence are matched, and fit
and evaluation seeds are disjoint. The two entity-span fits use 128 prompts on
Qwen continuation seed 50 and 64 on seed 51 (SHA-256 hashes in the released
manifest). OLMo seeds 60 and 61 use 32 prompts and cumulatively causal layers
12/15/18/21. All four checkpoints receive full-vocabulary $k=25$
reconstruction and the first Qwen also receives $k=100$. Two evaluation seeds per checkpoint increase
episode coverage, so they are not independent trained-checkpoint replications.
The 32- and 128-prompt seed-50 fits give identical entity-span transfer counts, and
separate 64-prompt output-layer fits supply positive controls (Qwen 59/64 at
$\alpha=8$, OLMo 64/64 at $\alpha=4$).

The structured control adds a third effector: a two-move policy head whose
output is a pair of grid moves rather than a token, with an observation variant
in which a hidden cell signal is fed back. Its counts are the last row of
Table~\ref{tab:controls}. It jointly trains rank-16 LoRA and one linear
$2560\!\rightarrow\!8$ head. Its logits are reshaped to two simultaneous
four-way predictions and optimized by the mean cross-entropy over both moves, and
the grid endpoint is derived offline. Five of 22 standard-recipe attempts
through the analysis cutoff pass the pre-specified 85\% gate in both cue orders, and
all five receive exact causal analysis. Six action-warmup variants fail and are not
pooled with the standard recipe, and all failures remain archived. On disjoint
seeds, four-layer full-state scans localize the retained path to layers 20--23.
Separate 32-prompt exact mask-matched lenses are fit before component evaluation.
Each checkpoint contributes 64 held-out episodes per binding.

For the feedback control, source and donor share the room-dependent first move,
layout, and balanced hidden cell signal. The signal is inserted as a fixed
Gaussian embedding not tied to a token. The model is rerun with the same mask
and the intervention reapplied, and a fixed turn rule combines its recomputed entity
action with the signal. This is an observation-containing recomputation control,
not a recurrent-state or learned-feedback test.

\section{Natural-prose scan tables}
\label{app:natural}

This appendix gives the full counts behind Section~\ref{sec:natural}. The
runbook, code, and per-episode records will be released with the paper.

Table~\ref{tab:natural-scan} is the preregistered positive-control scan, 64
episodes per layer, patching the kept item's token. Naming denominators for
Nemotron exclude the episodes whose clean or donor naming answer was wrong,
leaving 28 of 64 per layer. Main-run skip counts for the property consumer at layer 16 (name and
letter had none): Base 22 clean-incorrect and 28 donor-incorrect of 256;
Instruct 11 and 15. No span mismatches occurred.

\begin{figure}[tb]
    \centering
    \includegraphics[width=\linewidth]{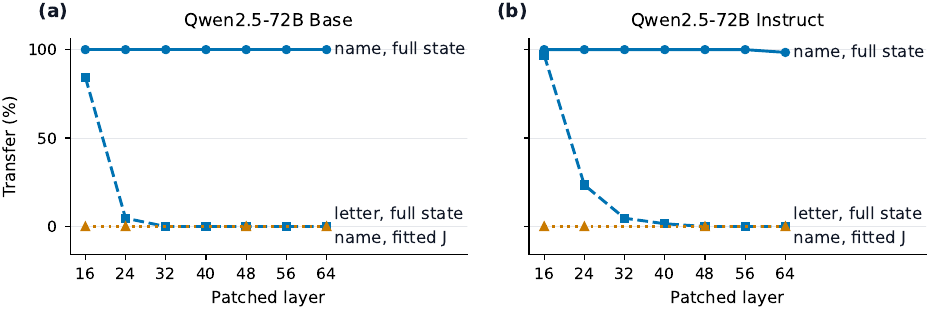}
    \caption{Full-state patches of the kept item's token in frozen Qwen2.5-72B,
    64 episodes per layer. Naming can be redirected from every layer scanned.
    The letter consumer is redirected substantially only from layer 16. Fitted J bases
    at this token redirect nothing at any layer (Table~\ref{tab:natural-memory}
    and Appendix~\ref{app:natural}).}
    \label{fig:natural-depth}
\end{figure}

\paragraph{Where the shared state can be reached.}
Full-state transfer alone already shows the pattern
(Figure~\ref{fig:natural-depth}). Patching the kept token redirects naming
from every layer scanned, 16 through 64. It redirects the letter consumer only
at layer 16, with 54/64 and 62/64 transfers in Base and Instruct, falling to
3/64 and 15/64 at layer 24 and to near zero beyond. The state at this token
therefore keeps determining what the model says to the end of the network, but
stops being the state the other consumers read after the earliest layers.
Layer 16 is the preregistered layer for the subspace test, as the earliest at
which the full-state control passes for both naming and letter.

\begin{table}[h]
    \caption{Full-state positive-control scan at the kept item's token.}
    \label{tab:natural-scan}
    \centering
    \footnotesize
    \setlength{\tabcolsep}{4pt}
    \begin{tabular}{lrrrrrrr}
        \toprule
        Layer & 16 & 24 & 32 & 40 & 48 & 56 & 64 \\
        \midrule
        \multicolumn{8}{l}{\emph{Qwen2.5-72B Base, kept-token patch}} \\
        name & 64/64 & 64/64 & 64/64 & 64/64 & 64/64 & 64/64 & 64/64 \\
        letter & 54/64 & 3/64 & 0/64 & 0/64 & 0/64 & 0/64 & 0/64 \\
        \midrule
        \multicolumn{8}{l}{\emph{Qwen2.5-72B Instruct, kept-token patch}} \\
        name & 64/64 & 64/64 & 64/64 & 64/64 & 64/64 & 64/64 & 63/64 \\
        letter & 62/64 & 15/64 & 3/64 & 1/64 & 0/64 & 0/64 & 0/64 \\
        \midrule
        \multicolumn{8}{l}{\emph{Llama-3.1-Nemotron-70B-Instruct, kept-token patch}} \\
        name & 27/28 & 26/28 & 25/28 & 22/28 & 21/28 & 9/28 & 9/28 \\
        letter & 0/64 & 0/64 & 0/64 & 0/64 & 0/64 & 0/64 & 0/64 \\
        \midrule
        \multicolumn{8}{l}{\emph{Llama-3.1-Nemotron-70B-Instruct, whole-passage patch}} \\
        name & 27/28 & 27/28 & 19/28 & 9/28 & 8/28 & 5/28 & 5/28 \\
        letter & 46/64 & 25/64 & 0/64 & 0/64 & 0/64 & 0/64 & 0/64 \\
        \bottomrule
    \end{tabular}
\end{table}

\begin{table}[h]
    \caption{Readout positive control in natural prose. Counts are name
    transfers out of 256 when the final prompt token is patched. Instruct uses a
    16-prompt lens fitted blind on Instruct; the last two rows repeat it with
    the 96-prompt lens fitted on Instruct for the frozen-checkpoint assay.
    Base uses that 96-prompt Instruct lens, so its J columns are a
    cross-checkpoint test. The class-mean (CM) and raw unembedding bases need
    no lens and were run once per model. At layer 76, J is sufficient and its
    complement is dispensable; the class-mean basis carries most or all of the full effect at
    both layers.}
    \label{tab:natural-readout}
    \centering
    \footnotesize
    \setlength{\tabcolsep}{4pt}
    \begin{tabular}{llrrrrrrr}
        \toprule
        Model & Layer & Full & J & Non-J & CM & Non-CM & Unemb. & Non-unemb. \\
        \midrule
        Base & 72 & 242 & 104 & 37 & 217 & 0 & 69 & 61 \\
        Base & 76 & 256 & 256 & 0 & 256 & 0 & 256 & 0 \\
        Instruct & 72 & 213 & 135 & 3 & 218 & 0 & 56 & 16 \\
        Instruct & 76 & 255 & 256 & 0 & 256 & 0 & 255 & 0 \\
        Instruct, 96-prompt lens & 72 & 213 & 148 & 1 & -- & -- & -- & -- \\
        Instruct, 96-prompt lens & 76 & 255 & 256 & 0 & -- & -- & -- & -- \\
        \bottomrule
    \end{tabular}
\end{table}

At layers 48 and 64 the fitted J
coordinates rank the kept item first among the eight candidates in 256/256 and
236/256 Base episodes and 253/256 and 248/256 Instruct episodes. Lenses
fitted from only the first eight prompts give the same zeros.
Table~\ref{tab:natural-depth-j} extends the subspace test to the later layers
at which naming is still a valid positive control. Each layer uses a lens
fitted blind for that checkpoint from 16 WikiText prompts; the readability
column is the number of episodes in which the fitted J coordinates rank the
kept item first among the eight candidate entities at that token. Lenses
merged from only the first eight prompts give the same J and complement counts
at layers 48 and 64, with full-state, complement, and class-mean counts
changing by at most one episode.

\begin{table}[h]
    \caption{Naming transfer at the kept item's token, later layers, 256
    episodes. Fitted J redirects nothing at any layer although it reads the
    entity.}
    \label{tab:natural-depth-j}
    \centering
    \footnotesize
    \setlength{\tabcolsep}{4pt}
    \begin{tabular}{llrrrrrr}
        \toprule
        Model & Layer & Full & J & Non-J & Class-mean & Non-CM & J top-1 \\
        \midrule
        Base & 24 & 256 & 0 & 256 & 256 & 0 & -- \\
        Base & 48 & 256 & 0 & 256 & 256 & 1 & 256 \\
        Base & 64 & 256 & 0 & 256 & 256 & 0 & 236 \\
        \midrule
        Instruct & 24 & 256 & 0 & 256 & 256 & 0 & -- \\
        Instruct & 48 & 256 & 0 & 256 & 256 & 0 & 253 \\
        Instruct & 64 & 253 & 0 & 253 & 254 & 1 & 248 \\
        \bottomrule
    \end{tabular}
\end{table}

Before the readout control of Table~\ref{tab:natural-readout}, we tried the
same patch at the final prompt token at layers 48 and 64 with the fitted
lenses. The full-state patch itself transferred 0/256 names at layer 48 in
both models and 69/256 and 62/256 at layer 64 in Base and Instruct, because
the remaining layers reread the unpatched passage. A subspace patch cannot
pass a control that the full state fails, so those runs are uninformative
about the lens and are reported here only for completeness.

\end{document}